%% file: AAAI-AISI_arxiv.tex
\documentclass[letterpaper]{article}
\usepackage[preprint]{aaai2027}  
\usepackage[hyphens]{url}  
\usepackage{graphicx} 
\usepackage{natbib}  
\usepackage{caption} 
\usepackage{amsmath}
\usepackage{amssymb}
\usepackage{booktabs}

\newif\ifarxiv
\arxivtrue
\input{sections/front_matter}

\begin{document}

\maketitle

\input{sections/main_body}

\bibliography{references}

\clearpage
\onecolumn
\appendix
\setcounter{secnumdepth}{2}
\setcounter{figure}{0}
\setcounter{table}{0}
\renewcommand{\thefigure}{A\arabic{figure}}
\renewcommand{\thetable}{A\arabic{table}}
\input{sections/appendix}

\end{document}

%% file: sections/front_matter.tex
\ifarxiv
  \newcommand{\appfig}[2]{Appendix Figure~\ref{#1}}
  \newcommand{\apptab}[2]{Appendix Table~\ref{#1}}
  \newcommand{\appsec}[2]{Appendix~\ref{#1}}
\else
  \newcommand{\appfig}[2]{Appendix Figure~#2}
  \newcommand{\apptab}[2]{Appendix Table~#2}
  \newcommand{\appsec}[2]{Appendix~#2}
\fi

\ifarxiv
  \copyrighttext{Accepted to the AAAI-27 Special Track on AI for Social Impact. This extended version adds the appendices (former supplementary material).}
\fi

\title{False-Green-Aware AI Triage for Pedestrian Head-Protection CAE in Early Vehicle Design}

\author{
    Osamu Ito\textsuperscript{\rm 1,\rm 2},
    Jun Shiraishi\textsuperscript{\rm 1},
    Shin Saeki\textsuperscript{\rm 1},
    Akihiko Katagiri\textsuperscript{\rm 3},\\
    Yoshikazu Nakagawa\textsuperscript{\rm 1},
    Masato Sasaki\textsuperscript{\rm 1},
    Tomoaki Tatsukawa\textsuperscript{\rm 2}
}
\affiliations{
    \textsuperscript{\rm 1}Honda R\&D Co., Ltd., 4630 Shimotakanezawa, Haga-machi, Haga-gun, Tochigi, Japan\\
    \textsuperscript{\rm 2}Tokyo University of Science, 6-3-1 Niijuku, Katsushika-ku, Tokyo, Japan\\
    \textsuperscript{\rm 3}Honda Motor Co., Ltd., 8-1 Honcho, Wako-shi, Saitama, Japan\\
    osamu\_ito@jp.honda
}

%% file: sections/main_body.tex
\begin{abstract}
Pedestrian head protection for vehicle hoods is a safety-critical design task: before allocating scarce CAE resources to detailed head-impact analysis, engineers need an early view of the spatial distribution of Head Injury Criterion (HIC) values. We study a pre-CAE triage surrogate for early vehicle design using anonymized real development data from 22 vehicles of a single OEM and vehicle-level leave-one-out validation. The surrogate is not treated as a replacement for final CAE or certification; instead, we evaluate whether its deployment-time outputs can conservatively prioritize points for additional review. We define Green as HIC $<$ 650 and make \emph{false-green} points--predicted Green points that are truly non-Green--a primary target. Our central methodological finding is that average HIC error can be non-conservative for model selection: in our patch-baseline comparison, a lower-MAE model produced 51\% more false greens. We compare image, node-level, and graph models over HIC evaluation points. Node-level models with a fixed-grid joint readout achieve better Green-region reconstruction and fewer total false greens than independent CNN patch regression. In retrospective triage, ranking all points using only predicted HIC, predicted Green mask, margin, boundary, and local inconsistency lets the top 20\% of ranked points capture 67.7\% (Structural-4 GraphSAGE) and 76.0\% (Structural VGNN, saved single-seed) of false greens on vehicle-macro average, versus about 20\% for random review. These results support a false-green-aware triage workflow that prioritizes candidate regions for designer review and additional CAE while keeping final safety judgment outside the surrogate.
\end{abstract}

\ifarxiv\else
\begin{links}
    \link{Extended version}{https://arxiv.org/abs/XXXX.XXXXX}
\end{links}
\fi

\section{Introduction}
\label{sec:intro}

\begin{figure}[t]
\centering
\includegraphics[width=\columnwidth]{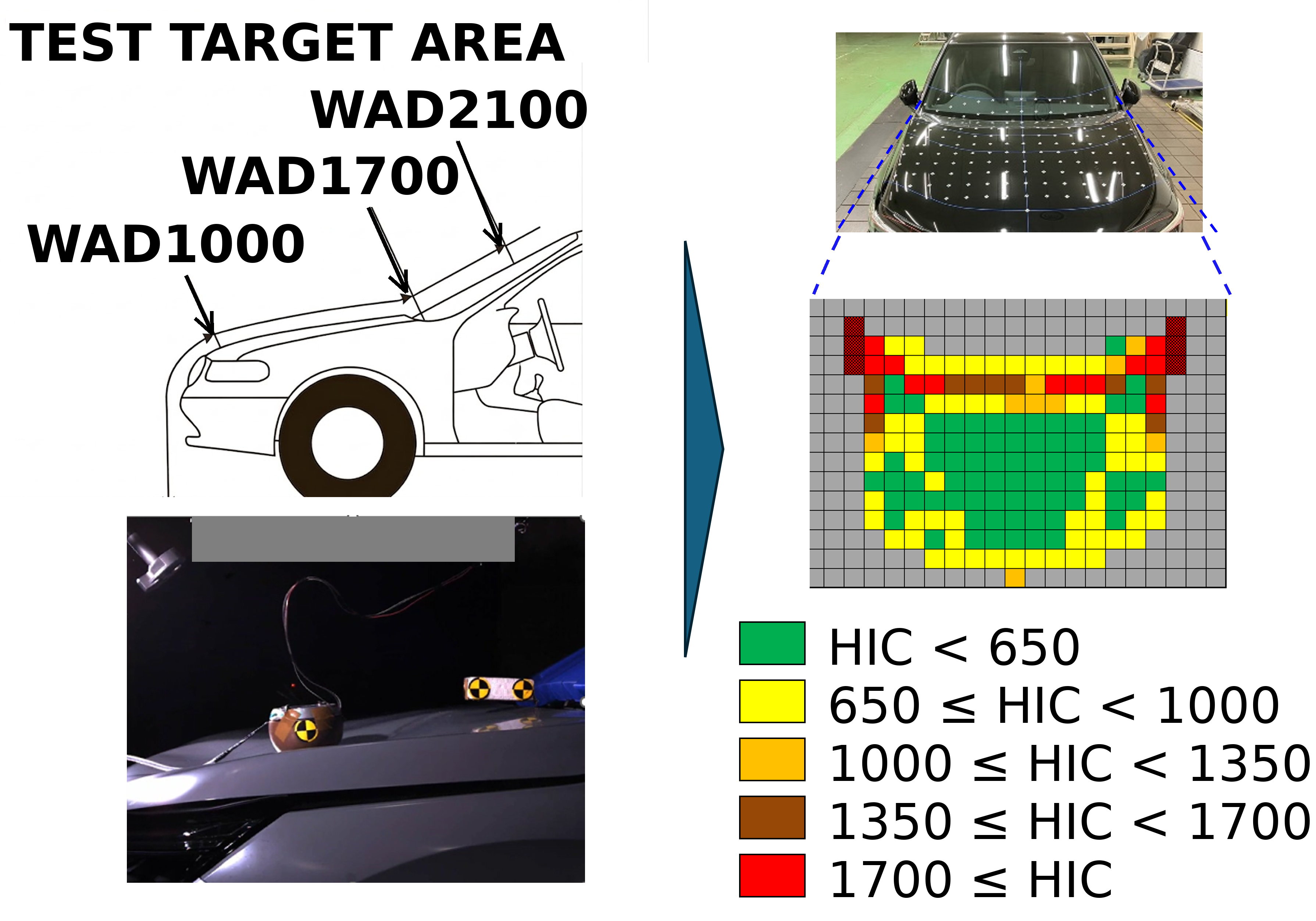}
\caption{Overview of pedestrian head-protection evaluation on the vehicle hood. Adult and child head impactors evaluate multiple points over the assessment area defined by the wrap-around distance (WAD) \citep{euroncap2025vru}. Vehicle-identifying regions are masked for anonymity.}
\label{fig:task}
\end{figure}

The World Health Organization reports that about 1.19 million people die in road traffic crashes each year, and more than half of traffic fatalities are vulnerable road users such as pedestrians \citep{who2023}. These deaths fall disproportionately on low- and middle-income countries and on road users outside the vehicle, which makes pedestrian protection a public-health problem as much as an engineering one \citep{who2023}. Pedestrian protection is therefore a central vehicle-safety task, addressed for example by UN Global Technical Regulation No.~9 and the Euro NCAP Vulnerable Road User assessment \citep{unece2008gtr9,euroncap2025vru}. In pedestrian head protection, the vehicle hood is evaluated by head-impactor simulations at multiple impact points, and the Head Injury Criterion (HIC) is computed for each point (Figure~\ref{fig:task}). Designers need to understand not only isolated HIC values, but also the spatial extent and boundary of low-injury regions over the hood.

In production development this assessment is constrained by time and CAE resources. Detailed pedestrian head-impact CAE requires CAD preparation, meshing, boundary-condition setup, simulation, and expert inspection, and it is not realistic to run all candidate shapes and all impact points early in design. A surrogate model can therefore provide a pre-CAE triage signal by indicating which candidate regions designers and CAE engineers should check first. Such prioritization should be conservative, while final safety judgments remain grounded in detailed CAE, testing, and the applicable assessment protocol. Because a hood design is manufactured into every unit of a vehicle model, decisions supported at this stage propagate fleet-wide; the same leverage that makes early triage valuable also makes non-conservative model errors costly to society.

The central risk in this setting is asymmetric. A model that underestimates the low-injury region may miss a design opportunity, but a model that overestimates it can mark a dangerous point as apparently acceptable. We define the Green region as HIC $<$ 650, following the low-injury color class used in Euro NCAP VRU head-impact assessment \citep{euroncap2025vru}, and call a point \emph{false green} when it is predicted Green but is not truly Green. False green is a non-conservative error: it can make an impact point look safe enough to defer, even though detailed CAE would show otherwise. For this reason, average regression error is not sufficient for evaluating a surrogate intended for design triage.

This work asks whether a small-data industrial surrogate can be evaluated and used in a way that is aligned with this risk structure. We use anonymized real development data from 22 vehicles acquired with a consistent hood-only CAE procedure within a single OEM. We compare pointwise-patch and full-render image baselines with node-level and graph HIC-map models, using vehicle-level leave-one-out cross validation (LOO-CV) so that each test fold is an unseen vehicle.

The contributions are threefold. First, we formulate HIC-map estimation as a false-green-aware pre-CAE triage problem and show that model selection by average HIC error alone can prefer surrogates with up to roughly 50\% more false greens (Table~\ref{tab:broad}). Second, we compare CNN, Transformer, node-level, and graph surrogates on real OEM development data using Green-region, boundary, and false-green metrics. Third, we retrospectively evaluate whether deployment-time surrogate outputs--predicted HIC, predicted Green mask, HIC-margin, predicted boundary, and local inconsistency--can rank inspection candidates likely to contain false green.

Operationally, this framing leads to a more specific question: if a surrogate is available in early design, can its outputs be turned into a review ranking that makes non-conservative errors less likely to remain hidden? Under this question, false green becomes a first-class validation target and review-budget behavior becomes part of model assessment. Because the analysis is retrospective, the resulting ranking performance should not be interpreted as a direct measurement of total effort reduction in a live project.

In the intended workflow, deployment-time surrogate outputs rank small-margin Green points and suspicious boundary regions for review before expensive CAE (Section~\ref{sec:disc}). Held-out truth is used only retrospectively to evaluate whether the prioritized points captured errors.

\section{Related Work}
\label{sec:related}

Machine-learning surrogates have previously been studied for pedestrian-protection CAE and HIC prediction. Earlier work includes patch-based CNN estimation of HIC values from rendered hood images \citep{ito2019esv}, design-variable-based HIC prediction for concept-stage guidance \citep{kaushik2021sae}, hybrid design-variable and convolutional models \citep{zhang2025dnn}, voxel or body-structure inputs with ResNet-type models \citep{tang2026deep}, and foundation-model-assisted pedestrian-protection design workflows \citep{ito2026fm4science}. These studies share the motivation of accelerating performance feedback, but their evaluation axes are typically HIC regression accuracy, classification accuracy, or design-exploration support, not the asymmetric triage risk that arises when predicted low-injury regions decide what to inspect first.

CNNs and Transformers such as ResNet, MobileNetV3, EfficientNet, ConvNeXt, and Swin Transformer are natural baselines for this task, extracting visual features from point-centered patches or full renders \citep{he2016resnet,howard2019mobilenetv3,tan2019efficientnet,liu2022convnext,liu2021swin}. However, a HIC map is closer to a physical response field than to an image category, industrial CAE labels are expensive, and larger image models do not necessarily give a better inductive bias with few vehicles.

Graph neural networks provide another route by explicitly modeling relations between evaluation points. GCN and GraphSAGE aggregate node features over graph neighborhoods \citep{kipf2017gcn,hamilton2017graphsage}, while Vision GNN treats visual information as node relations \citep{han2022vig}. Physical-field surrogates such as MeshGraphNet and Transolver further show the potential of geometry-aware learning from meshes, coordinates, and boundary conditions \citep{pfaff2021meshgraphnet,wu2024transolver}. Our setting is complementary: we study an intermediate industrial regime in which rendered patches are easy to prepare in early design, full geometry-aware standardization is still costly, and the immediate operational need is conservative triage rather than high-fidelity CAE replacement.

A further connection is human-AI decision support. Learning-to-defer methods train a predictor together with a policy that hands selected cases to a human expert \citep{madras2018predict,mozannar2020consistent}, and interaction guidelines for AI-infused systems emphasize making clear what the system can and cannot do \citep{amershi2019guidelines}. We share the premise that the deployed decision unit is the model plus the expert, not the model alone. Decision-focused learning likewise argues that predictions should be judged by downstream decision quality rather than average accuracy \citep{wilder2019melding}; we apply that principle at the evaluation and model-selection level. Our setting differs from learned deferral: the deferral resource is a concrete CAE review budget, the protected quantity is a domain-defined non-conservative error, and--with scarce labels and legible safety accountability--we evaluate fixed, transparent ranking signals rather than a learned policy.

This triage gap is especially visible in small proprietary datasets. The more relevant questions in a design review are whether the predicted Green region is spatially credible, whether the boundary is stable, and which points should not be trusted without further inspection; the pedestrian-protection surrogate literature has not usually separated these operational questions from ordinary prediction accuracy, so this work adds a risk-oriented evaluation layer built around false green and review candidates.

\section{Problem Setup and Models}
\label{sec:setup}

\subsection{Task and Data}
\label{sec:setup-task}

\begin{figure}[t]
\centering
\includegraphics[width=0.92\columnwidth]{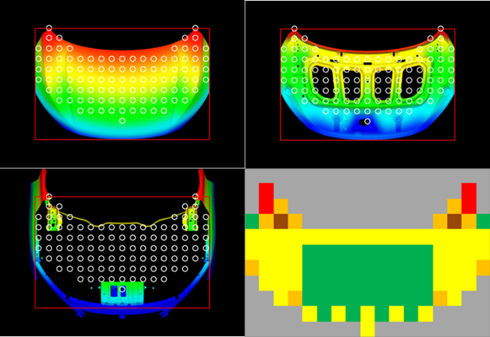}
\caption{Surrogate input-output correspondence. Rendered structure images are cropped around valid evaluation points; the lower-right panel is the CAE-derived HIC map used as supervision.}
\label{fig:io}
\end{figure}

The task is to predict a HIC map before detailed CAE; its valid-point grid is fixed by the assessment-area definition and known without CAE. Pointwise CNN and node-level models receive a local patch $x_{v,i}$ cropped around point $i$ of vehicle $v$ from renders of the outer skin, frame, and surrounding parts, whereas Swin receives the aligned full render $I_v$. Each continuous estimate $\hat h_{v,i}$ is thresholded into a HIC color class and Green/non-Green label; Figure~\ref{fig:io} shows the point-level correspondence.

The dataset consists of anonymized real development data from 22 vehicles. Each vehicle has a different production hood structure, and the supervision signal was obtained by a consistent hood-only head-impact CAE procedure. To make the proprietary data construction auditable, \appfig{fig:a1}{A1} shows the hood-only CAE condition with common surrounding-part spring characteristics and consistent body-attachment constraints, and \appfig{fig:patch}{A2} shows how rendered layers are converted into point-level training samples. The dataset is small compared with general machine-learning benchmarks, but it reflects the high-cost label regime of industrial CAE. Across the cohort there are 1,674 valid evaluation points, with 27--106 per vehicle.

Evaluation uses vehicle-level LOO-CV. In each fold, one vehicle is held out for testing and the remaining 21 vehicles are used for training. We do not use random point-level splits, because nearby points from the same vehicle would otherwise appear in both train and test. Unless otherwise stated, metrics are computed over valid evaluation points for each held-out vehicle and then macro-averaged over the 22 folds. False-green count (FP) is reported as the total number of non-Green ground-truth points predicted as Green across held-out folds.

The evaluation points follow practical placement at roughly 100\,mm pitch rather than a normalized ratio of hood size, so vehicles with larger assessment regions have more valid points and different absolute distances to boundaries. This matters because local patches may look similar even when global hood position, edge distance, or relation to a structural member differs; we keep the practical placement because it matches the engineering workflow, but interpret hard cases with this limitation in mind.

Because the number of valid points differs by vehicle, most metrics are vehicle-macro averages, so a large hood cannot dominate the paper-level score. Total FP is instead reported as a count over all held-out folds, because each missed false-green point can create an additional review or rework item.

\subsection{Metrics and Triage}
\label{sec:setup-metrics}

We evaluate ordinary HIC prediction and decision-oriented map quality together. HIC-class Accuracy measures agreement after discretizing HIC into the five Euro NCAP color bands with boundaries at 650, 1000, 1350, and 1700. MAE measures continuous HIC error. Green Precision, Recall, F1, and IoU evaluate the binary map for HIC $<$ 650. Boundary F1 and ASSD evaluate how well the predicted Green/non-Green boundary matches the true boundary. False Green is treated separately because it is the non-conservative error most relevant to pre-CAE triage.

These metrics intentionally separate different design meanings. Green Recall measures how much of the true low-injury region is recovered, which is useful for finding design opportunities. Green Precision and FP measure whether the predicted low-injury region is over-optimistic. Boundary F1 and ASSD measure whether the transition line between Green and non-Green is spatially credible. A model can look good on MAE while placing the boundary poorly, or have high Green Recall while producing many false greens, so the evaluation avoids reducing the task to a single scalar.

For a new design candidate, however, there is no CAE ground truth, so Green Precision and False Green cannot be observed directly. We therefore perform a retrospective triage evaluation using saved LOO predictions. For each held-out vehicle, all valid evaluation points are ranked by a deployment-time score computed only from predicted HIC, predicted Green mask, margin to HIC$=$650, predicted boundary, and local spatial inconsistency. With review budget $K\%$, the top $K\%$ of points are selected as review candidates. False-green catch@$K$ is the fraction of actual false greens contained in that review set, computed only after the held-out CAE truth is revealed for evaluation.

Formally, let $\hat{h}_{v,i}$ be the predicted HIC at valid point $i \in \Omega_v$ of held-out vehicle $v$, $\hat{g}_{v,i}$ the predicted Green label, and $g_{v,i}$ the ground truth revealed only for evaluation. The review set $R_v(K)$ collects the $\lceil \frac{K}{100}|\Omega_v| \rceil$ points with the highest score $s_{v,i}$, and with the false-green set $F_v=\{i \in \Omega_v : \hat{g}_{v,i}=\mathrm{Green},\ g_{v,i}=\mathrm{nonGreen}\}$,
\begin{equation}
\mathrm{catch}^{\mathrm{FG}}_v(K)=\frac{|R_v(K)\cap F_v|}{|F_v|}.
\end{equation}
Each point is ranked by the following equal-weight composite; tildes denote min--max normalization within the held-out vehicle:
{\small
\begin{equation}
\begin{aligned}
s_{v,i}&=\tfrac13\left(\tilde a^{\mathrm{margin}}_{v,i}+\tilde a^{\mathrm{bdry}}_{v,i}+\tilde a^{\mathrm{inc}}_{v,i}\right),\\[-1pt]
a^{\mathrm{margin}}_{v,i}&=-|\hat h_{v,i}-650|,\quad
a^{\mathrm{bdry}}_{v,i}=\tfrac1{1+d_{v,i}},\\[-1pt]
a^{\mathrm{inc}}_{v,i}&=\left\langle|\hat h_{v,i}-\hat h_{v,j}|\right.\\[-3pt]
&\qquad\left.+250\times\mathbf 1[\hat g_{v,i}\ne\hat g_{v,j}]\right\rangle_{j\in\mathcal N_4(i)} .
\end{aligned}
\label{eq:triage-score}
\end{equation}
}
Here $\mathbf 1[\cdot]$ is the indicator (1 when its condition holds and 0 otherwise), $d_{v,i}$ is distance to the predicted Green/non-Green boundary, $\mathcal N_4(i)$ is the physical 4-neighborhood, and $\langle\cdot\rangle$ is its mean. The margin is computed only for predicted-Green points and set to 0 otherwise after normalization; 250 is a fixed scale. All inputs are deployment-time outputs, and weights and normalization are fixed without held-out-truth tuning. \appsec{sec:supp-triage}{B} gives edge cases, and \appfig{fig:triage}{A3} illustrates the protocol.

The ranking target is all valid evaluation points, not only predicted Green points. This is deliberate. A predicted non-Green point near the boundary, or a point with high local inconsistency relative to neighboring predictions, can still be a useful review candidate because it may reveal a boundary shift or a local map artifact. The score is thus an inspection-priority heuristic under a limited budget, not a false-green classifier.

\subsection{Model Family}
\label{sec:models}

The image baselines comprise five pointwise patch CNNs--LeNet5 \citep{lecun1998gradient}, ResNet18 \citep{he2016resnet}, MobileNetV3-Small \citep{howard2019mobilenetv3}, EfficientNet-B0 \citep{tan2019efficientnet}, and ConvNeXt \citep{liu2022convnext}--and full-image Swin \citep{liu2021swin}. The CNNs process each local patch $x_{v,i}$ without inter-point communication; Swin jointly predicts from the aligned $3\times650\times950$ render $I_v$ through shifted-window attention. Their raw outputs and common post-processing are
\begin{equation}
\begin{aligned}
\tilde h_{v,i}
  &=\rho_{\theta_\rho}\!\left(\phi_{\theta_\phi}(x_{v,i})\right),
  &&\text{CNN},\\
\tilde H_v
  &=f^{\mathrm{Swin}}_{\theta_s}(I_v),
  &&\text{Swin},\\
\hat H_v
  &=\tfrac{1}{2}\!\left[
  \tilde H_v+\operatorname{flip}_{\mathrm{LR}}(\tilde H_v)\right],
  &&\text{reported}.
\end{aligned}
\end{equation}
Here $\tilde H_v$ is the raw map, assembled from $\tilde h_{v,i}$ for a CNN, and $\hat H_v$ is the common left--right-post-symmetrized map used for metrics. Thus, independent refers only to pointwise CNN inference before this map-level post-processing.

The node-level family uses a fixed $13\times19$ slot grid $\mathcal{V}$; $\Omega_v\subseteq\mathcal{V}$ denotes slots with valid HIC labels, and patches outside $\Omega_v$ are zero-filled. Each slot starts from $z_{v,i}^{(0)}=\phi_\theta(x_{v,i})$. Given $E_v$ and incoming neighborhood $\mathcal{N}_v(i)$, a message-passing layer updates
\begin{equation}
z_{v,i}^{(\ell+1)} =
\mathrm{MP}_\ell
\left(
z_{v,i}^{(\ell)}, \{z_{v,j}^{(\ell)} : j \in \mathcal{N}_v(i)\}
\right).
\end{equation}
Updated slot features are concatenated in grid order to jointly regress the HIC map; edge models can thus share information before readout.

We separate graph source from message-passing layer. The graph source defines which points are connected: no graph, physical 4-neighborhood (Structural-4), physical 8-neighborhood, feature-space $k$NN, and matched random graphs. For the no-graph controls, we keep the same node-level batching, shared encoder, and regression head, but disable aggregation over explicit inter-point edges, so each block reduces to a per-node transformation. This removes edge-based message passing while retaining vehicle-level joint prediction. All node-level models, including CNN-only, use the same fixed-grid joint readout after per-node normalization; hence it, not message passing or shared statistics, is the only cross-point pathway. The message-passing layer defines how node features are aggregated: Vanilla GCN, GraphSAGE, and a VGNN block based on Vision GNN. This separation is important because a good result on one layer does not prove that a physical graph source is universally best. \appfig{fig:design}{A4} summarizes the ablation design; \appsec{sec:supp-training}{F.6} and \apptab{tab:training-settings}{A7} record the computing environment and final training settings.

Structural-4 connects adjacent evaluation points in the up/down/left/right grid directions and is the most physically interpretable; Structural-8 adds diagonals. Feature-space $k$NN tests whether patch similarity is more useful than physical adjacency, and random graphs are controls with comparable neighbor counts but no rule.
\section{Experiments}
\label{sec:exp}

\subsection{Reliable Risk Maps for Triage}
\label{sec:exp-map}

Before ranking points for additional CAE, we ask which surrogates produce useful risk maps. Table~\ref{tab:broad} first compares model families without explicit edges. The no-graph VGNN and GraphSAGE rows outperform the image baselines on most risk-map metrics, and no-graph GraphSAGE is best on every reported metric, with 112 FP versus 214 for ResNet18 and 226 for EfficientNet-B0. Thus, Table~\ref{tab:broad} does not yet show that graph edges help; it shows that treating the fixed evaluation grid as a jointly read node set is promising. Encoder, batching, and readout also differ across families, so the cause is not isolated. EfficientNet-B0 further has lower MAE than LeNet5 (163.0 vs 169.4) but 51\% more false greens (226 vs 150), motivating selection by false greens, Green-region reconstruction, and boundary quality alongside MAE. Table~\ref{tab:ablation} therefore tests graph source and message-passing block explicitly.

\begin{table*}[t]
\centering
\small
\setlength{\tabcolsep}{2.5pt}
\begin{tabular}{llrrrrrrrrr}
\toprule
Model & Graph source & Acc & MAE & Green Prec. & Green Rec. & Green F1 & Green IoU & B-F1@1 & ASSD & FP \\
\midrule
ConvNeXt & -- & 0.4820 & 205.7 & 0.7101 & 0.5113 & 0.5656 & 0.3878 & 0.6904 & 1.0006 & 228 \\
MobileNetV3-Small & -- & 0.5616 & 173.3 & 0.7145 & 0.6677 & 0.6760 & 0.5221 & 0.7832 & 0.8183 & 249 \\
LeNet5 & -- & 0.5806 & 169.4 & 0.7964 & 0.6365 & 0.6914 & 0.5387 & 0.7295 & 0.8710 & 150 \\
SwinTransformer & -- & 0.5993 & 171.8 & 0.7901 & 0.7123 & 0.7225 & 0.5911 & 0.7244 & 0.9513 & 170 \\
ResNet18 & -- & 0.6027 & 160.7 & 0.7578 & 0.7577 & 0.7318 & 0.5870 & 0.7388 & 0.9045 & 214 \\
EfficientNet-B0 & -- & 0.6148 & 163.0 & 0.7524 & 0.7721 & 0.7482 & 0.6041 & 0.7730 & 0.8723 & 226 \\
VGNN block & No graph & 0.6327 & 175.8 & 0.8481 & 0.7444 & 0.7742 & 0.6497 & 0.7863 & 0.7926 & 133 \\
GraphSAGE & No graph & \textbf{0.6603} & \textbf{154.9} & \textbf{0.8733} & \textbf{0.7904} & \textbf{0.8116} & \textbf{0.6971} & \textbf{0.8214} & \textbf{0.7475} & \textbf{112} \\
\bottomrule
\end{tabular}
\caption{Broad model comparison on 22-car LOO-CV. No-graph rows are node-level controls without explicit edges.}
\label{tab:broad}
\end{table*}

\begin{table*}[t]
\centering
\small
\setlength{\tabcolsep}{2.5pt}
\begin{tabular}{llrrrrrrrrr}
\toprule
Layer & Graph source & Acc & MAE & Green Prec. & Green Rec. & Green F1 & Green IoU & B-F1@1 & ASSD & FP \\
\midrule
VGNN block & No graph & 0.6327 & 175.8 & 0.8481 & 0.7444 & 0.7742 & 0.6497 & 0.7863 & 0.7926 & 133 \\
VGNN block & Feature kNN-4 & 0.6246 & 174.5 & 0.8523 & 0.7273 & 0.7667 & 0.6416 & 0.8022 & 0.8224 & 119 \\
VGNN block & Feature kNN-8 & 0.6173 & 178.5 & 0.8436 & 0.7308 & 0.7664 & 0.6383 & 0.8110 & 0.7980 & 129 \\
VGNN block & Random-4 & 0.6415 & 166.8 & \textbf{0.8657} & 0.7360 & 0.7838 & 0.6585 & 0.8058 & \textbf{0.7289} & \textbf{103} \\
VGNN block & Structural-4 & \textbf{0.6497} & \textbf{158.5} & 0.8638 & \textbf{0.7592} & \textbf{0.7887} & \textbf{0.6631} & \textbf{0.8193} & 0.7558 & 120 \\
VGNN block & Structural-8 & 0.6288 & 172.4 & 0.8485 & 0.7289 & 0.7684 & 0.6429 & 0.8146 & 0.7403 & 127 \\
\midrule
GraphSAGE & No graph & 0.6603 & 154.9 & 0.8733 & \textbf{0.7904} & 0.8116 & \textbf{0.6971} & 0.8214 & 0.7475 & 112 \\
GraphSAGE & Feature kNN-4 & \textbf{0.6666} & 146.4 & \textbf{0.8763} & 0.7871 & \textbf{0.8126} & 0.6954 & 0.8416 & 0.7167 & \textbf{106} \\
GraphSAGE & Feature kNN-8 & 0.6596 & 153.0 & 0.8585 & 0.7833 & 0.7965 & 0.6786 & 0.8226 & 0.7513 & 125 \\
GraphSAGE & Random-4 & 0.6602 & \textbf{145.3} & 0.8676 & 0.7867 & 0.8118 & 0.6927 & 0.8312 & \textbf{0.6951} & 109 \\
GraphSAGE & Structural-4 & 0.6571 & 155.9 & 0.8560 & 0.7761 & 0.7959 & 0.6756 & \textbf{0.8436} & 0.7340 & 123 \\
GraphSAGE & Structural-8 & 0.6560 & 156.5 & 0.8589 & 0.7670 & 0.7910 & 0.6682 & 0.8263 & 0.7696 & 124 \\
\midrule
CNN only (no MP) & -- & 0.6222 & 160.6 & 0.8596 & 0.7443 & 0.7697 & 0.6408 & 0.7899 & 0.8138 & 124 \\
Vanilla GCN & Structural-4 & 0.6361 & 154.5 & 0.8238 & 0.7732 & 0.7774 & 0.6540 & 0.8348 & 0.7473 & 147 \\
\bottomrule
\end{tabular}
\caption{Graph-source and message-passing-layer ablations on 22-car LOO-CV. Bold marks the best graph source within each fixed-layer block. The Structural-4 rows, CNN-only control, and Vanilla GCN form the layer comparison; all message-passing variants use three layers/blocks.}
\label{tab:ablation}
\end{table*}

Table~\ref{tab:ablation} answers two follow-up questions in the saved single-seed setting. First, graph source matters differently by layer: Structural-4 is best on six of nine VGNN metrics, while GraphSAGE favors Feature kNN-4 for classification/FP, no graph for Green coverage, Random-4 for MAE/ASSD, and Structural-4 for Boundary F1. Second, holding the physically interpretable Structural-4 source fixed, GraphSAGE is best on six of nine layer-comparison metrics---Accuracy, Green Recall/F1/IoU, Boundary F1, and ASSD---whereas VGNN is best for Green Precision and FP. Vanilla GCN wins only MAE and has the most false greens (147). Table~\ref{tab:ablation} therefore identifies GraphSAGE as the strongest overall map/boundary-quality layer and VGNN as the conservative lower-FP alternative. Table~\ref{tab:seed} next tests whether the GraphSAGE conclusion persists across seeds.

\begin{table}[t]
\centering
\small
\setlength{\tabcolsep}{4pt}
\begin{tabular*}{\columnwidth}{@{\extracolsep{\fill}}lccc@{}}
\toprule
Metric & \shortstack{VGNN\\1 block} & \shortstack{VGNN\\2 blocks} & \shortstack{GraphSAGE\\3 layers} \\
\midrule
Acc & 0.630$\pm$0.018 & 0.636$\pm$0.017 & \textbf{0.649$\pm$0.012} \\
MAE & 163.6$\pm$6.1 & 164.2$\pm$6.8 & \textbf{154.5$\pm$3.2} \\
Green Prec. & \textbf{0.867$\pm$0.008} & 0.860$\pm$0.007 & 0.863$\pm$0.006 \\
Green Rec. & 0.745$\pm$0.019 & 0.752$\pm$0.014 & \textbf{0.767$\pm$0.015} \\
Green F1 & 0.773$\pm$0.019 & 0.779$\pm$0.018 & \textbf{0.792$\pm$0.009} \\
Green IoU & 0.650$\pm$0.023 & 0.654$\pm$0.018 & \textbf{0.671$\pm$0.012} \\
B-F1@1 & 0.793$\pm$0.039 & 0.815$\pm$0.026 & \textbf{0.835$\pm$0.007} \\
ASSD & 0.778$\pm$0.055 & 0.778$\pm$0.041 & \textbf{0.756$\pm$0.030} \\
FP & 116.7$\pm$8.7 & 119.0$\pm$7.3 & \textbf{115.7$\pm$5.9} \\
\bottomrule
\end{tabular*}
\caption{Three-seed stability of representative Structural-4 models. Values are mean $\pm$ standard deviation; FP is the 22-fold total per seed, and the best mean per metric is in bold.}
\label{tab:seed}
\end{table}

Table~\ref{tab:seed} then checks this preference across seeds. GraphSAGE has the best mean on eight of nine metrics, including FP (115.7); one-block VGNN leads only Green Precision. Thus, GraphSAGE is the best multi-seed map-quality choice. FP gaps are small and three-block VGNN remains single-seed, so Section~\ref{sec:exp-triage} retains VGNN only as the observed lower-FP alternative.

\begin{figure}[!t]
\centering
\includegraphics[width=\columnwidth]{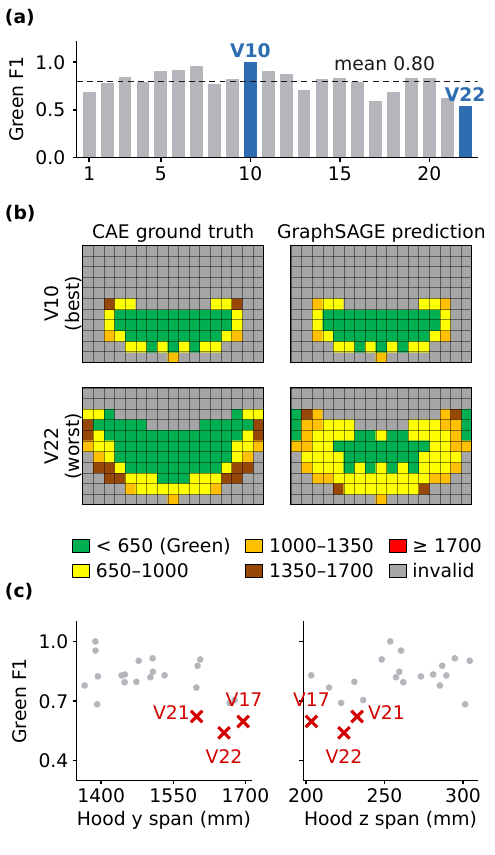}
\caption{Vehicle-level behavior of GraphSAGE on Structural-4 using the saved single-seed LOO predictions. (a) Green F1 across the 22 held-out vehicles, highlighting the best vehicle V10 and worst vehicle V22. (b) CAE ground truth and predicted HIC maps for V10 and V22. (c) Green F1 versus hood $y$- and $z$-span; red crosses mark the three hard cases V17, V21, and V22. Panels (b)--(c) are retrospective diagnostics.}
\label{fig:qualitative-maps}
\end{figure}

Figure~\ref{fig:qualitative-maps} shows how the GraphSAGE result varies across held-out vehicles. In the saved Structural-4 prediction set, V10 is the best vehicle by Green F1 (1.000), whereas V22 is the worst (0.539). Their maps show a near-exact reconstruction for V10 and a substantially contracted predicted Green region for V22. The geometry panels place the three lowest-F1 vehicles (V17, V21, and V22) within the observed hood-span distribution; these are post-hoc diagnostics, not deployment-time ranking signals.

\subsection{Prioritizing Points for Additional CAE}
\label{sec:exp-triage}

We now test the central operational question: can surrogate outputs alone rank false greens---predicted-Green but truly non-Green points---near the top of the review queue for additional CAE? We apply the fixed composite score to saved single-seed LOO predictions from ResNet18, EfficientNet-B0, Structural-4 VGNN, and Structural-4 GraphSAGE. This matches the intended deployment unit: one fixed model generates the queue, while held-out CAE truth only evaluates it.

Table~\ref{tab:triage-main} reports the result when only the top-scored 20\% of evaluation points are reviewed. To avoid reading catch independently of base prediction quality, it also reports Green F1 and total FP. Structural VGNN and GraphSAGE retain higher Green F1 (0.7887 and 0.7959) than the two CNNs, while Structural VGNN has the fewest FP (120) and the highest catch@20 (76.0\%). Across the four models, the score captures 67.7--76.0\% of false greens on vehicle-macro average, compared with 20.2--21.1\% under random review. Thus, roughly two thirds to three quarters of the non-conservative errors are concentrated in one fifth of the evaluation points. However, the vehicle-level bootstrap CIs for the two graph models are wide and overlap (\apptab{tab:ci}{A1}), so the observed catch advantage is not a statistically established model difference.

\begin{table}[!ht]
\centering
\small
\begin{tabular*}{\columnwidth}{@{\extracolsep{\fill}}lrrrr@{}}
\toprule
Model & Green F1 & FP & \shortstack{FG catch\\@20} & \shortstack{Random FG\\@20} \\
\midrule
ResNet18 & 0.7318 & 214 & 0.722 & 0.211 \\
EfficientNet-B0 & 0.7482 & 226 & 0.708 & 0.203 \\
Structural VGNN & 0.7887 & \textbf{120} & \textbf{0.760} & 0.202 \\
GraphSAGE & \textbf{0.7959} & 123 & 0.677 & 0.206 \\
\bottomrule
\end{tabular*}
\caption{Retrospective pre-CAE triage at $K=20\%$. Green F1 characterizes base map quality. Ranking uses only deployment-time surrogate outputs; held-out CAE truth is used only for evaluation.}
\label{tab:triage-main}
\end{table}

\begin{figure}[!t]
\centering
\includegraphics[width=\columnwidth]{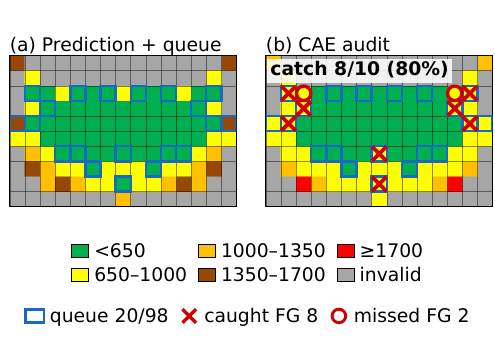}
\caption{Retrospective V11 triage with Structural VGNN (Structural-4, saved single-seed). (a) Prediction-only top-20\% queue (blue). (b) Audit after revealing CAE truth; crosses/circles mark eight caught/two missed false greens. Table~\ref{tab:triage-main} gives the 22-vehicle aggregate.}
\label{fig:triage-example}
\end{figure}

Figure~\ref{fig:triage-example} makes the ranking concrete for Structural VGNN, the model with the highest observed catch@20 in Table~\ref{tab:triage-main}. For held-out vehicle V11, the fixed score selects 20 of 98 valid points using the prediction alone (panel a). After CAE truth is revealed only for evaluation (panel b), eight of ten false greens lie in the same queue, giving catch@20 of 80.0\%; two false greens are missed. This fold illustrates how the queue operates, while the all-vehicle evidence is the aggregate result in Table~\ref{tab:triage-main}.

These results support a concrete operating point for false-green triage. Structural VGNN at the nominal HIC threshold of 650, followed by the fixed equal-weight composite ranking, has the fewest false greens (120) and the highest catch@20\% (76.0\%) while retaining Green F1 of 0.7887; GraphSAGE has slightly higher Green F1 (0.7959). We therefore use the Structural VGNN top-20\% queue as the default when false-green capture is the priority. This does not establish overall model superiority; the vehicle-bootstrap intervals overlap (\apptab{tab:ci}{A1}).

All queues in Table~\ref{tab:triage-main} use one fixed equal-weight composite. Table~\ref{tab:score-signals} compares its false-green catch@20\% with each constituent ranking signal used alone.

\begin{table}[!ht]
\centering
\footnotesize
\begin{tabular*}{\columnwidth}{@{\extracolsep{\fill}}lrrrr@{}}
\toprule
Ranking signal & R18 & Eff.-B0 & VGNN & SAGE \\
\midrule
Pred.-Green margin & 0.588 & 0.572 & 0.689 & 0.635 \\
Pred. boundary & 0.400 & 0.459 & 0.473 & 0.542 \\
Local inconsistency & 0.406 & 0.348 & 0.328 & 0.342 \\
Equal-weight composite & \textbf{0.722} & \textbf{0.708} & \textbf{0.760} & \textbf{0.677} \\
\bottomrule
\end{tabular*}
\caption{False-green catch@20\% of the fixed composite versus each constituent ranking signal used alone, from saved single-seed LOO predictions.}
\label{tab:score-signals}
\end{table}

The composite is higher for all four models; for Structural VGNN, catch rises from 0.689 with the strongest single signal to 0.760, and for GraphSAGE from 0.635 to 0.677. This supports using one transparent composite for Table~\ref{tab:triage-main}, but it is not a leave-one-component-out ablation and does not establish that equal weights are optimal.

The review budget $K$ follows the required capture target. The top-20\% queue is the reference setting; for Structural VGNN, 80\% and 90\% catch require 32.3\% and 37.9\% review, respectively (\apptab{tab:budget}{A5}). These estimate ranking quality, not labor savings; catch must be read with total FP because a high-FP model can still catch a large fraction.

\FloatBarrier
\section{Operational Implications and Limitations}
\label{sec:disc}

The results support a two-stage use: select a surrogate that limits total false greens, then rank its residual risk under a review budget. A residual-rework proxy (\apptab{tab:rework}{A6}) illustrates why both stages matter. Without review, it is 214--226 person-day equivalents for the CNN models and 120--123 for the node-level/graph models; at $K=20\%$, these values fall to 86--87 and 35--46. The 8-hour-per-miss factor only sets the scale (\appsec{sec:supp-rework}{F.5}), so this is not measured labor saving.

\begin{figure}[!ht]
\centering
\includegraphics[width=\columnwidth]{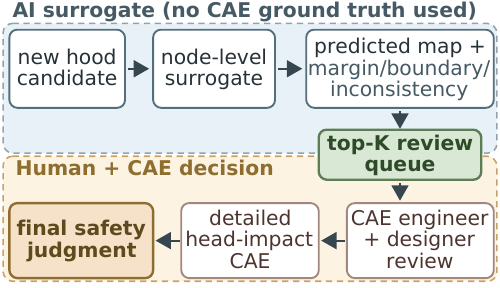}
\caption{Intended review workflow: deployment-time surrogate outputs feed a top-$K$ review queue; safety-relevant dispositions remain with the CAE engineer, detailed CAE, and the assessment protocol.}
\label{fig:workflow}
\end{figure}

An informal review with four pedestrian head-protection CAE engineers was consistent with this use. They viewed the map as a way to surface small-margin Green points and boundary regions, not as final safety checking. In Figure~\ref{fig:workflow}, the surrogate produces the map and top-$K$ queue; the engineer decides which queued points become detailed head-impact runs.

Deployment requires guardrails: $K$ should reflect design phase and risk tolerance; high-risk regions should remain eligible for CAE despite favorable predictions; and near-threshold HIC, fragmented Green regions, or outlying geometry should expand the budget. The three lowest-IoU GraphSAGE vehicles (V17, V21, V22; Green IoU 0.425, 0.451, 0.369) are examined post hoc with GT-derived diagnostics in \apptab{tab:hardcase}{A2}, \appfig{fig:hard}{A5}, \appfig{fig:c1}{A6}, and \appsec{sec:supp-hardcase}{F.1}. These results motivate safeguards but do not establish causes; deployment must use predicted-map proxies and geometry metadata instead of GT-derived quantities.

Several limitations follow (\appsec{sec:supp-limitations}{F.7}). First, this is retrospective offline validation: the ranking excludes held-out CAE truth, but catch and residual rework are evaluated after truth is known. Second, transfer beyond one OEM and one hood-only CAE condition is unverified. Third, single-seed triage matches operational use of one fixed model, but catch variability under retraining was not evaluated; model-to-model rankings are provisional, whereas improvement over random review is robust. Fourth, the equal-weight score is hand-designed. Finally, the practitioner review is informal and comes from the same industrial context as the data.

Accordingly, we do not claim measured effort reduction, certified-safety improvement, or CAE replacement. The contribution is a false-green-aware evaluation and review-budget protocol, together with evidence that fixed-grid node-level joint prediction is a strong small-data baseline and that deployment-time outputs can rank additional-CAE candidates. Although the vehicle data are proprietary, the definitions, per-vehicle maps, and CAE schematic support replication on other datasets. Future work should test prospective use and transfer across vehicle categories, CAE setups, and design teams. The same audit pattern may apply to other expert-review pipelines, but requires domain-specific validation.

\section{Conclusion}
\label{sec:concl}

The main findings are:
\begin{itemize}
    \item Mean HIC error alone is insufficient for model selection: among the patch CNNs, the lower-MAE model produced 51\% more false greens.
    \item Joint prediction of all evaluation points produced better Green-region maps and fewer false greens than independent patch prediction. GraphSAGE was the most stable map model across seeds, although no graph source was always best.
    \item The prediction-only triage score concentrated false greens near the top of the queue. Reviewing 20\% of the points captured 67.7--76.0\% of false greens, compared with about 20\% under random review. The GraphSAGE--VGNN ordering remains provisional because their confidence intervals overlap and triage used single-seed predictions.
\end{itemize}

In use, the surrogate ranks points for additional CAE. Engineers choose the detailed CAE runs and make the final safety judgment.

%% file: sections/appendix.tex
\section{Hood-Only CAE Condition and Patch-to-Node Construction}
\label{sec:supp-data}

\begin{figure}[!htbp]
\centering
\includegraphics[width=0.50\textwidth]{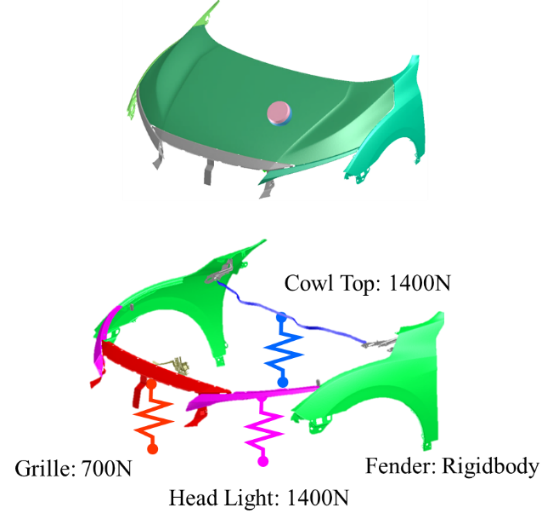}
\caption{Schematic of the hood-only CAE condition used to obtain the HIC-map supervision signals. The parts surrounding the hood are represented as common spring characteristics, and body-attachment regions such as the fender and grille are set as constraint conditions consistent across vehicles.}
\label{fig:a1}
\end{figure}

\begin{figure}[!htbp]
\centering
\includegraphics[width=0.95\textwidth]{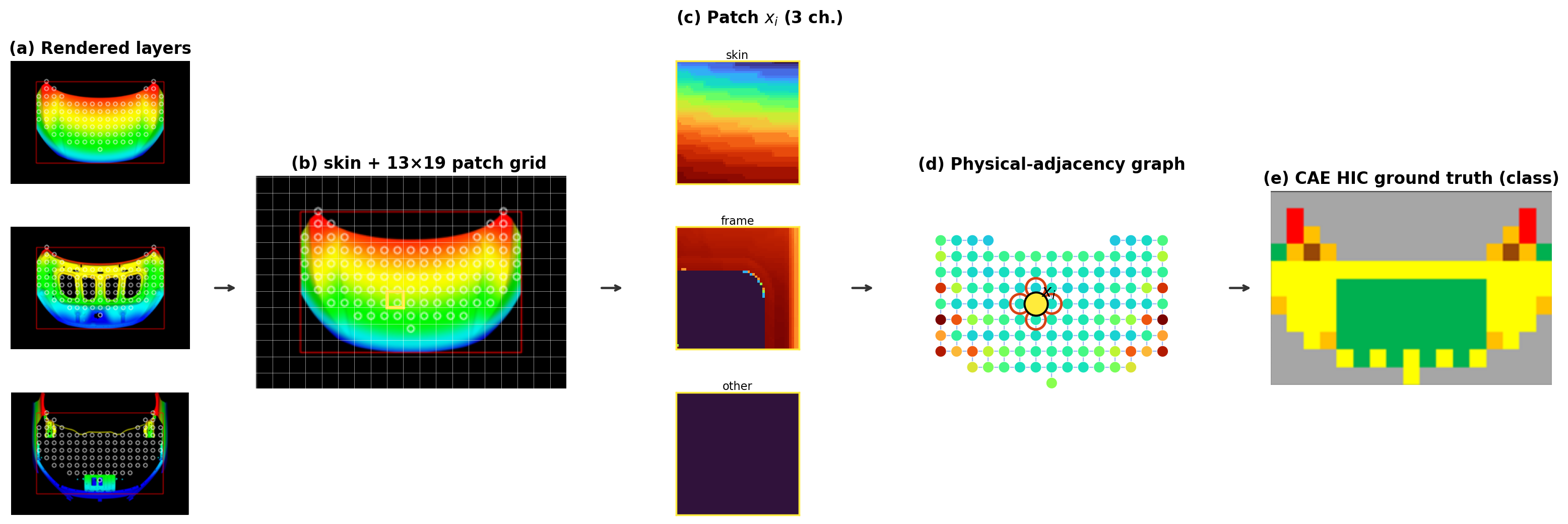}
\caption{Flow of constructing node-level HIC prediction from a rendered image. (a) The three layers--outer skin, frame, and surrounding parts--are rendered individually; (b) they are composited and divided into a $13\times19$ patch grid, and one patch is cropped at the location of each HIC evaluation point. (c) One patch consists of three channels (skin / frame / other) and is converted into a node feature $z_i^{(0)}$ by the image encoder. (d) In a graph model, evaluation points are nodes and the relations between evaluation points are edges, aggregating the features of neighboring nodes. Yellow denotes the target node; orange denotes an example of the physical 4-neighborhood. (e) The supervision value of each node is the HIC value obtained from CAE analysis. The white line visualizes the Green/non-Green boundary at HIC$=$650 and is not used as model input.}
\label{fig:patch}
\end{figure}

\subsection*{Dataset scope, preprocessing, and availability}

\begin{figure}[!htbp]
\centering
\includegraphics[width=\textwidth,height=0.90\textheight,keepaspectratio]{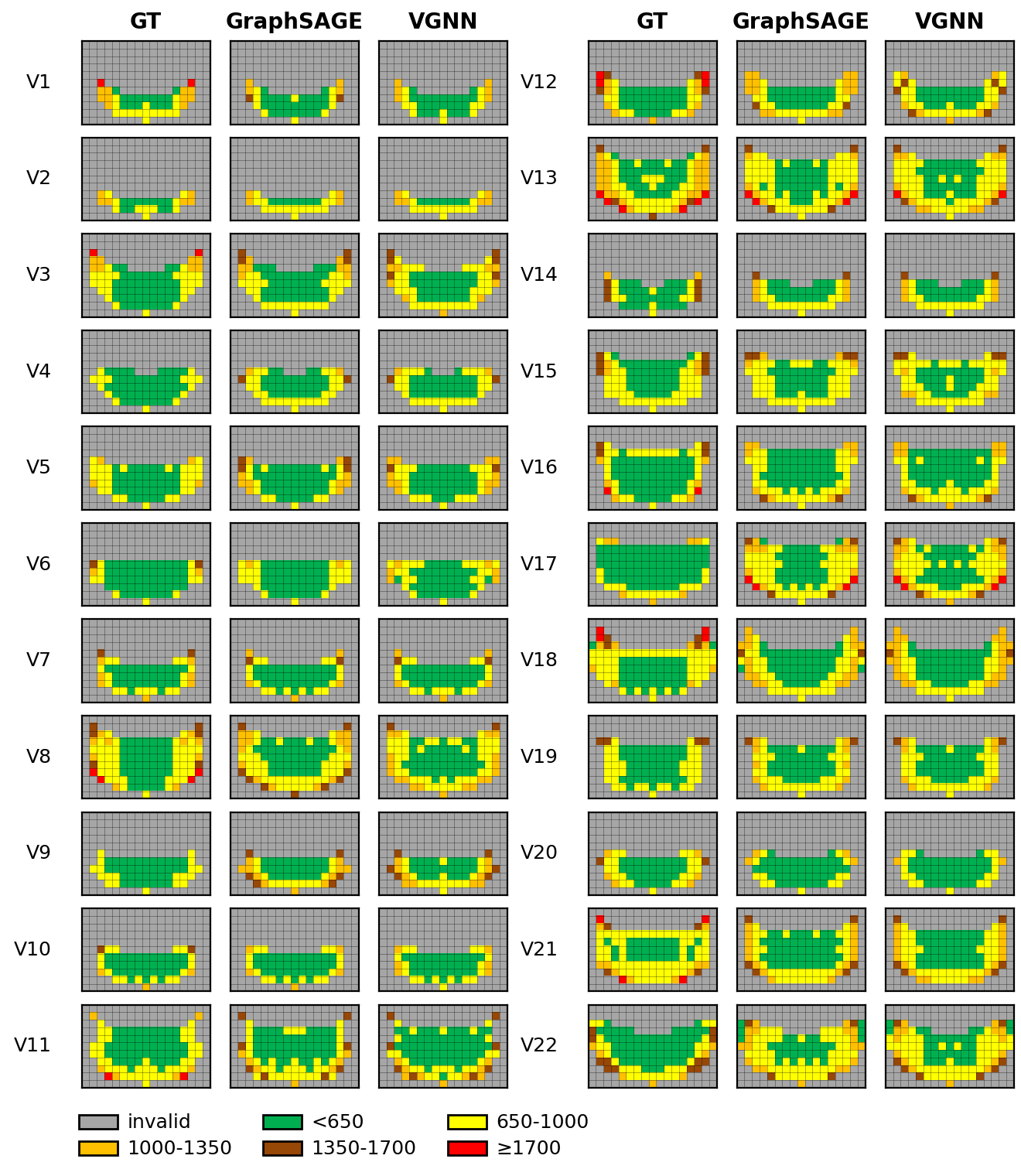}
\caption{GT, GraphSAGE, and VGNN block predicted HIC maps for the 22 vehicles, arranged in two vehicle blocks. Colors denote HIC classes for valid points, and gray cells are invalid grid points.}
\label{fig:c1}
\end{figure}

The 22-vehicle analysis cohort was fixed before the model comparisons and was used unchanged for every row of the reported LOO-CV comparisons. Across the cohort there are 1,674 valid HIC evaluation points, with 27--106 points per vehicle (mean 76.1, median 76). Using the five HIC bands adopted in the paper, the aggregate counts are 872 for HIC$<650$, 568 for $650\leq$HIC$<1000$, 141 for $1000\leq$HIC$<1350$, 63 for $1350\leq$HIC$<1700$, and 30 for HIC$\geq1700$. These are anonymized aggregate statistics; Figure~\ref{fig:c1} supplies the corresponding per-vehicle spatial distributions without disclosing vehicle identities or geometry files.

Each vehicle is represented on a $13\times19$ grid. Three aligned grayscale render layers (outer skin, frame, and surrounding parts), each at $950\times650$ pixels, are cropped into a $50\times50$ patch centered on each valid evaluation point. Image intensity is divided by 255 and the HIC regression target by 2,000 during training; invalid grid cells are zero-filled and excluded from the loss and all reported metrics. The practical evaluation-point pitch is approximately 100\,mm, as stated in Section~\ref{sec:setup-task}. Each LOO fold uses 21 vehicles for training and one vehicle for evaluation, with no additional validation split. Section~\ref{sec:supp-training} records model-specific training and post-processing details.

The source geometry, structural layout, and pointwise CAE responses describe unreleased production-development assets and therefore cannot be distributed or licensed for public research use. To our knowledge, publicly available pedestrian-assessment results and generic CAD/CAE benchmarks do not jointly provide (i) internal production-hood structure rendered in the same three layers, (ii) pointwise HIC supervision generated under one consistent hood-only CAE condition across multiple real vehicle designs, and (iii) the evaluation-point relations needed for the node-level comparison. Public assessment scores therefore cannot substitute scientifically for the paired geometry--response data used to test generalization to an unseen vehicle. To support protocol-level replication despite this restriction, we provide the CAE-condition schematic, construction diagram, anonymized aggregate statistics, all 22 ground-truth/predicted map visualizations, full metric and triage definitions.

\clearpage
\section{Pre-CAE Triage Protocol: Full Definitions and Edge Cases}
\label{sec:supp-triage}

\subsection{Map-Quality Metric Definitions}
\label{sec:supp-metrics}

Let $\Omega_v$ be the valid cells of held-out vehicle $v$, $h_{v,i}$ the CAE HIC, and $\hat h_{v,i}$ the prediction. MAE is
\begin{equation}
\mathrm{MAE}_v=\frac{1}{|\Omega_v|}\sum_{i\in\Omega_v}|\hat h_{v,i}-h_{v,i}|.
\end{equation}
HIC-class Accuracy uses the upper-inclusive bands $(0,650]$, $(650,1000]$, $(1000,1350]$, $(1350,1700]$, and $(1700,\infty)$ and averages $\mathbf{1}[c(\hat h_{v,i})=c(h_{v,i})]$ over $\Omega_v$. Green is $h\leq650$ in the implementation; no GT or predicted value in this cohort equals a band boundary, so these upper-inclusive conventions coincide with the strict-inequality convention used in the main text (Green: HIC $<$ 650). From the pointwise Green true-positive, false-positive, and false-negative counts, Green Precision, Recall, and IoU are $TP/(TP+FP)$, $TP/(TP+FN)$, and $TP/(TP+FP+FN)$; Green F1 is the harmonic mean of Precision and Recall. Unless a total count is explicitly reported, each metric is first computed per vehicle and then macro-averaged over vehicles for which it is defined.

For the spatial metrics, the Green boundary $\partial G$ is the set of Green grid cells having a physical 4-neighbor that is valid and non-Green (a Green cell at the outer grid edge is also a boundary cell). For boundary point sets $A$ and $B$, let $d(a,B)=\min_{b\in B}\|a-b\|_2$ in grid-cell units. At tolerance $\tau$,
\begin{equation}
P_\tau=\frac{1}{|\partial\hat G|}\sum_{a\in\partial\hat G}\mathbf{1}[d(a,\partial G)\leq\tau],\qquad
R_\tau=\frac{1}{|\partial G|}\sum_{b\in\partial G}\mathbf{1}[d(b,\partial\hat G)\leq\tau],
\end{equation}
and Boundary F1@$\tau$ is $2P_\tau R_\tau/(P_\tau+R_\tau)$. The paper reports $\tau=1$. The average symmetric surface distance is
\begin{equation}
\mathrm{ASSD}=\frac{1}{2}\left(
\frac{1}{|\partial\hat G|}\sum_{a\in\partial\hat G}d(a,\partial G)
+\frac{1}{|\partial G|}\sum_{b\in\partial G}d(b,\partial\hat G)
\right).
\end{equation}
If either boundary is empty, Boundary F1 and ASSD are undefined for that vehicle and are excluded from the corresponding macro average. The motivations for reporting regression, Green-region, boundary, and false-green views separately are given in Section~\ref{sec:setup-metrics}.

\begin{figure}[!htbp]
\centering
\includegraphics[width=0.90\textwidth]{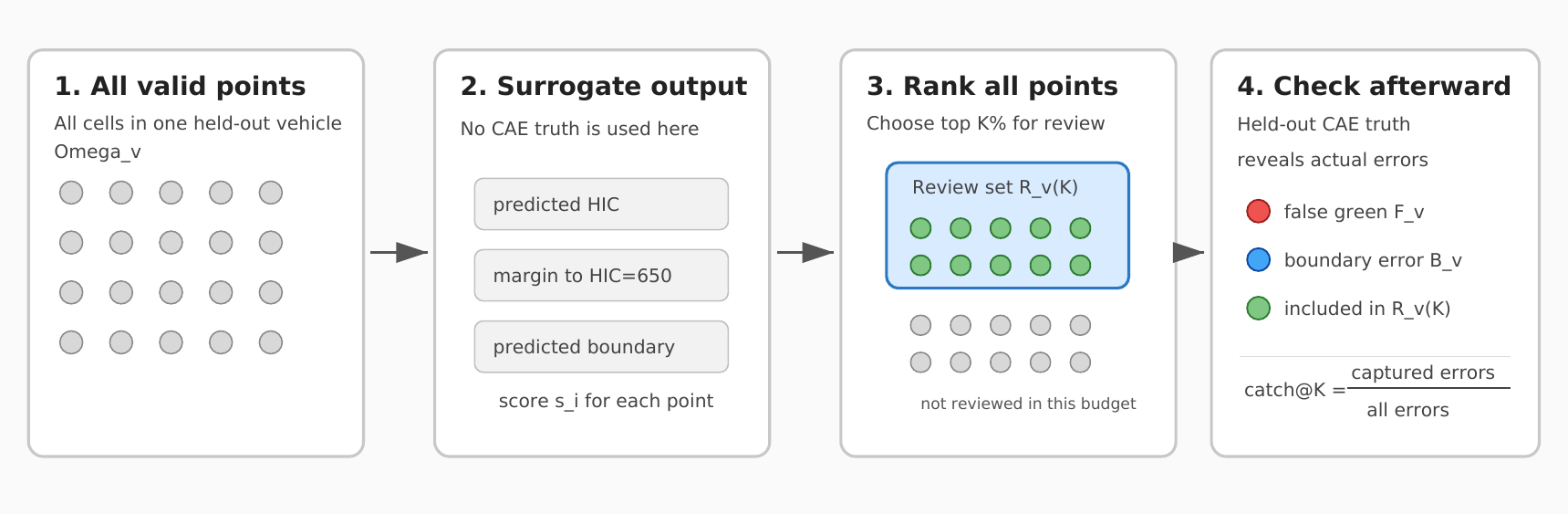}
\caption{Conceptual diagram of catch@$K$ evaluation in pre-CAE triage. Ranking of review candidates uses only surrogate outputs such as predicted HIC, margin, and predicted boundary; the held-out CAE ground truth is used only to evaluate post hoc how many false greens and boundary errors were captured.}
\label{fig:triage}
\end{figure}

Let $\hat{h}_{v,i}$ be the predicted HIC at evaluation point $i$ of held-out vehicle $v$, $\hat{g}_{v,i}$ the predicted Green label, $g_{v,i}$ the true Green label, and $\Omega_v$ the set of valid evaluation points. Let $s_{v,i}$ be the inspection-priority score. With a review budget of $K\%$, the review set is
\begin{equation}
m_v(K)=\left\lceil \tfrac{K}{100}|\Omega_v| \right\rceil, \qquad
R_v(K)=\{i\in\Omega_v: s_{v,i} \text{ is among the top } m_v(K)\}.
\end{equation}
The false-green set and catch are
\begin{equation}
F_v=\{i\in\Omega_v:\hat{g}_{v,i}=\mathrm{Green},\ g_{v,i}=\mathrm{nonGreen}\},
\qquad
\mathrm{catch}^{\mathrm{FG}}_v(K)=\frac{|R_v(K)\cap F_v|}{|F_v|}.
\end{equation}
The boundary-error set and catch are
\begin{equation}
B_v=\{i\in\Omega_v: \hat{g}_{v,i}\ne g_{v,i},\
\exists j\in\mathcal{N}_4(i) \text{ such that } g_{v,j}\ne g_{v,i}\},
\qquad
\mathrm{catch}^{\mathrm{B}}_v(K)=\frac{|R_v(K)\cap B_v|}{|B_v|}.
\end{equation}
Folds with empty $F_v$ or $B_v$ are excluded from the corresponding vehicle-macro average. The held-out CAE ground truth is used to determine $F_v$ and $B_v$, but the ranking of review candidates uses neither the true HIC nor the true boundary.

The combined score is the equal-weight average of three components computed from deployment-time surrogate outputs. First, the small-margin component prioritizes predicted Green points near HIC$=$650:
\begin{equation}
a^{\mathrm{margin}}_{v,i}=-|\hat{h}_{v,i}-650|.
\end{equation}
This raw score is computed only for predicted Green points, min-max normalized within each held-out vehicle, and set to 0 for predicted non-Green points after normalization. Second, the predicted-boundary component uses the grid distance $d_{v,i}$ to the predicted Green/non-Green boundary:
\begin{equation}
a^{\mathrm{boundary}}_{v,i}=\frac{1}{1+d_{v,i}}.
\end{equation}
Third, local spatial inconsistency reflects predicted-HIC differences and predicted Green/non-Green flips with physical 4-neighbors:
\begin{equation}
a^{\mathrm{inc}}_{v,i}
=
\frac{1}{|\mathcal{N}_4(i)|}\sum_{j\in \mathcal{N}_4(i)}|\hat{h}_{v,i}-\hat{h}_{v,j}|
+
250\times
\frac{1}{|\mathcal{N}_4(i)|}\sum_{j\in \mathcal{N}_4(i)}\mathbf{1}[\hat{g}_{v,i}\ne\hat{g}_{v,j}].
\end{equation}
After min-max normalization of each component within the held-out vehicle, the combined score is
\begin{equation}
s_{v,i}
=
\frac{1}{3}
\left(
\tilde{a}^{\mathrm{margin}}_{v,i}
+
\tilde{a}^{\mathrm{boundary}}_{v,i}
+
\tilde{a}^{\mathrm{inc}}_{v,i}
\right).
\end{equation}
If a component has zero finite range within a vehicle, its normalized value is set to 0 for all valid points of that vehicle. The weights and normalization procedure are fixed across folds and models and are not tuned with held-out CAE ground truth.

\subsection*{Bootstrap uncertainty of catch@$K$}

The triage analysis uses saved single-seed LOO predictions, so we quantify the uncertainty of the vehicle-macro catch values by a vehicle-level percentile bootstrap: held-out vehicles are resampled with replacement ($B=10{,}000$, fixed RNG seed), and the macro average of per-vehicle catch@$K$ is recomputed for each resample. Folds with no false-green points are excluded because catch is undefined there; the graph models have fewer false greens and therefore more excluded folds ($n=16$ vs.\ $n=21$ for the CNN baselines). Table~\ref{tab:ci} reports 95\% CIs. The intervals are wide and overlap heavily across models, which is why the main text does not claim a firm catch-based ordering between Structural VGNN and GraphSAGE and instead reads catch together with total FP.

\begin{table}[!htbp]
\centering
\small
\begin{tabular}{lrccc}
\toprule
Model & $n$ folds & catch@10\% & catch@20\% & catch@30\% \\
\midrule
ResNet18 & 21 & 0.489 [0.372, 0.618] & 0.722 [0.622, 0.824] & 0.772 [0.680, 0.863] \\
EfficientNet-B0 & 21 & 0.451 [0.364, 0.551] & 0.708 [0.613, 0.801] & 0.843 [0.771, 0.909] \\
Structural VGNN & 16 & 0.511 [0.345, 0.682] & 0.760 [0.597, 0.898] & 0.783 [0.617, 0.923] \\
GraphSAGE & 16 & 0.564 [0.389, 0.739] & 0.677 [0.505, 0.836] & 0.692 [0.519, 0.852] \\
\bottomrule
\end{tabular}
\caption{Vehicle-macro false-green catch@$K$ with vehicle-level percentile-bootstrap 95\% CIs ($B=10{,}000$). Values are computed from the saved single-seed LOO predictions used in the triage tables of the main text; folds with zero false greens are excluded.}
\label{tab:ci}
\end{table}

\clearpage
\section{Ablation Design Overview}
\label{sec:supp-design}

\begin{figure}[!htbp]
\centering
\includegraphics[width=0.76\textwidth]{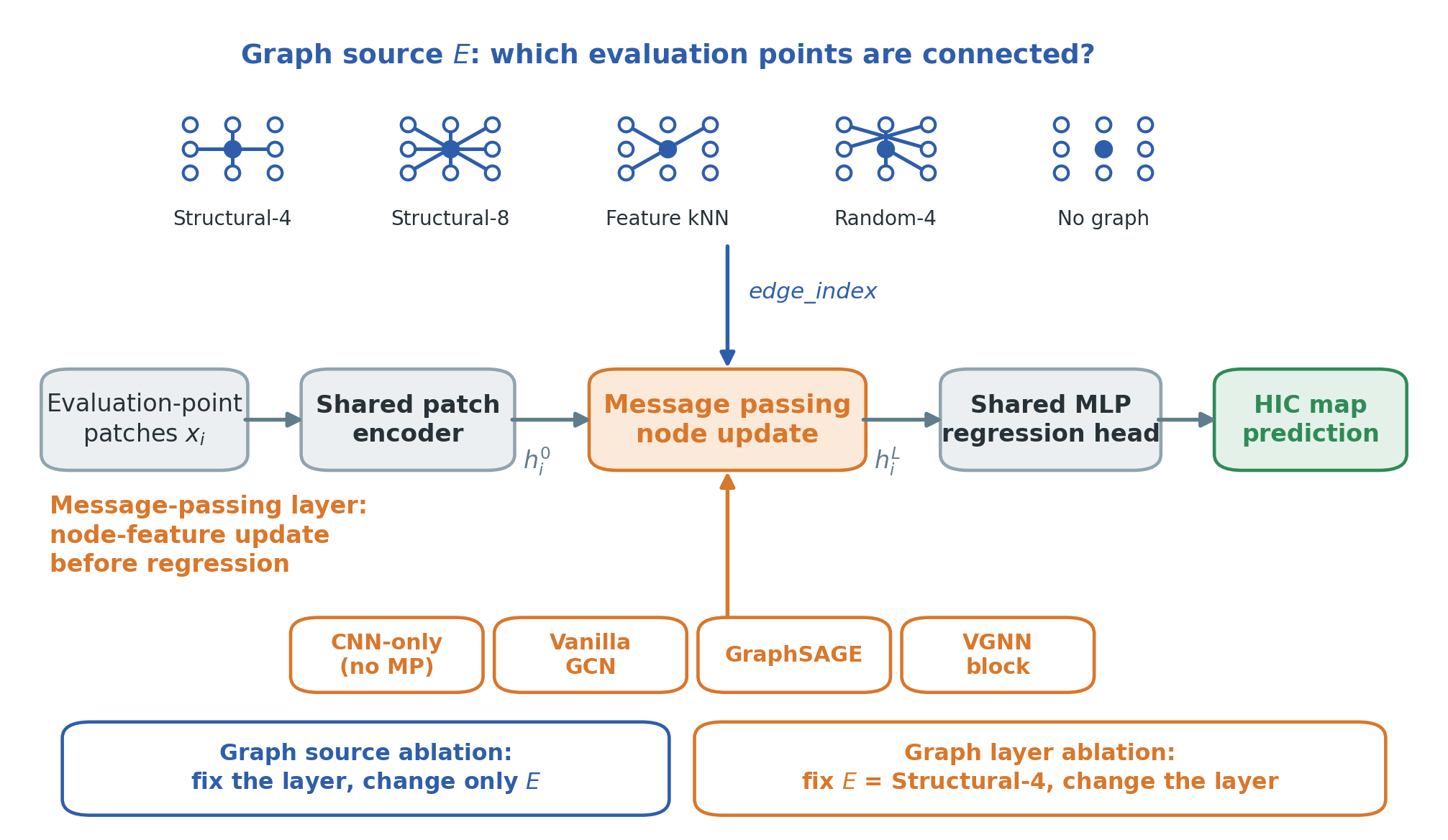}
\caption{Ablation design separating the graph source and the message-passing layer. The graph source defines which HIC evaluation points are connected, and the graph layer defines how node features are aggregated on a given graph. This separation lets us disentangle the effect of the graph source from the effect of the message-passing layer.}
\label{fig:design}
\end{figure}

\section{Hard-Case Diagnostics and Geometry}
\label{sec:supp-hard}

Table~\ref{tab:hardcase} lists the three vehicles with the lowest GraphSAGE Green IoU, together with post-hoc, GT-derived diagnostics. These quantities use the held-out CAE ground truth and are therefore not deployment-time signals; they diagnose failure modes (Section~\ref{sec:supp-hardcase}) rather than rank new designs.

\begin{table}[!htbp]
\centering
\begin{tabular}{lrrrrrrc}
\toprule
Vehicle & IoU & GT Green & Near 650 & Green regions & Largest region & BdyC & Y/Z span \\
\midrule
V17 & 0.425 & 0.750 & 0.221 & 1 & 1.000 & 3.06 & 98/7 \\
V21 & 0.451 & 0.262 & 0.117 & 5 & 0.778 & 7.70 & 71/30 \\
V22 & 0.369 & 0.562 & 0.143 & 1 & 1.000 & 4.04 & 84/21 \\
\bottomrule
\end{tabular}
\caption{GraphSAGE hard cases by anonymized vehicle ID. Post-hoc GT diagnostics: Near 650 = fraction of GT-HIC in 600--700; BdyC = boundary complexity; Y/Z span = hood-span percentile ranks.}
\label{tab:hardcase}
\end{table}

\begin{figure}[!htbp]
\centering
\includegraphics[width=0.95\textwidth]{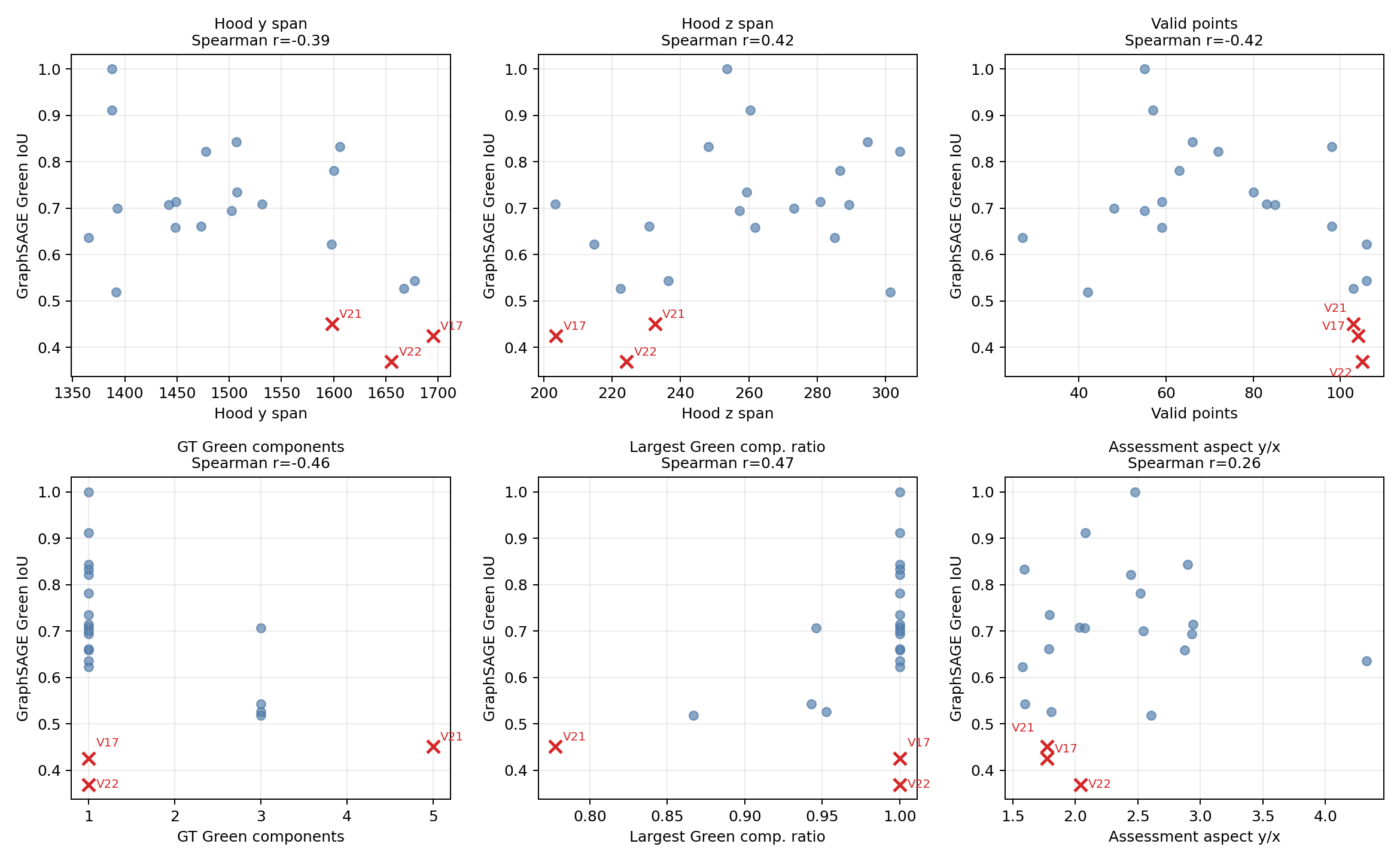}
\caption{Hard-case geometry view for GraphSAGE. Each point is one vehicle, and the red $\times$ labels use the same anonymized vehicle IDs as Table~\ref{tab:hardcase} and Figure~\ref{fig:c1}. The hood $y$/$z$-span panels show the same span view as Figure~\ref{fig:qualitative-maps}(c), but with Green IoU (the hard-case selection metric) rather than Green F1 on the vertical axis, alongside additional geometry dimensions.}
\label{fig:hard}
\end{figure}

\clearpage
\section{Per-Vehicle GT and Predicted HIC Maps (22-car LOO)}
\label{sec:supp-maps}

\clearpage
\section{Extended Discussion}
\label{sec:supp-extended}

This section restores discussion material that was compressed out of the main text for space. It adds detail to the residual-rework proxy, the hard-case analysis, and the limitations, and records the training and infrastructure details, without changing any claim of the main text.

\subsection{Hard-Case Failure Modes and Deployment-Time Detection}
\label{sec:supp-hardcase}

The nature of the failure differs across the three GraphSAGE hard cases of Table~\ref{tab:hardcase} (anonymized IDs V17, V21, V22; Figure~\ref{fig:hard}). V17 (Green IoU 0.425) has a high fraction of evaluation points whose ground-truth HIC lies in 600--700 (0.221), so a small regression error near the Green/non-Green threshold flips labels; for such vehicles, intensively reviewing points with a small predicted-HIC margin is the appropriate operation. V21 (IoU 0.451) has a true Green region split into five connected components with high boundary complexity (7.70), showing that local patches and simple neighbor aggregation struggle to reproduce fragmented Green regions and complex boundary topology. V22 (IoU 0.369) has simple Green connectivity but lies at the edge of the geometry distribution (large Y-span, small Z-span percentiles), suggesting missing global-geometry information such as the absolute position of evaluation points, the distance to the hood boundary, and the impact-point position relative to the whole vehicle. These diagnostics are post-hoc analyses using held-out CAE truth; they support a hypothesis--errors that are hard to explain from local patches alone remain, and adding global geometry has value--rather than a causal proof.

Operationally, a new design candidate has no CAE ground truth, so true hard cases cannot be identified in advance; a realistic operation instead detects hard-case-like signs and switches to conservative review. Signals available at deployment time include geometric metadata (Y/Z span, the number of valid evaluation points, the absolute-position distribution of evaluation points, the distance to the hood boundary) and predicted-map proxies (the fraction of small-margin predicted Green, the complexity of the predicted Green boundary, local spatial inconsistency, the number of predicted-Green fragments). When these deviate from the past validation distribution, the corresponding vehicle or region can be prioritized for additional CAE or designer review; the thresholds are operational parameters to be set on a retrospective validation set according to acceptable risk and CAE resources.

On the modeling side, the missing information should be added explicitly and incrementally--impact-point coordinates, boundary distances, global position relative to the vehicle, local curvature, evaluation-point density, and distances to structural members--verifying by ablation which geometry-aware inputs reduce false green and boundary errors. Geometry-aware neural solvers such as MeshGraphNet and Transolver (Section~\ref{sec:related}) are promising here, but they require consistent meshes, physical coordinates, and material/contact/boundary conditions across vehicles. Our setting is an intermediate, practical regime that performs conservative pre-CAE triage from rendered images and inter-point relations before such a dataset exists; it is complementary to, not competitive with, geometry-aware solvers, and combining them with the false-green-aware evaluation framework is a natural next step.

\subsection{Conservative Predicted-Green Threshold Sweep}
\label{sec:supp-threshold}

A natural alternative to false-green-aware model selection is to make any model conservative by lowering the threshold used to declare a point \emph{predicted} Green, while the ground-truth Green definition stays fixed at HIC $< 650$. Table~\ref{tab:sweep} sweeps this predicted-Green threshold over $\{650, 600, 550\}$ for two patch baselines and the two Structural-4 graph models, using the same saved single-seed LOO predictions as the main text.

\begin{table}[!htbp]
\centering
\begin{tabular}{lrrrr}
\toprule
Model & Pred.\ threshold & FP & Green Recall & Green IoU \\
\midrule
LeNet5 & 650 & 150 & 0.637 & 0.539 \\
LeNet5 & 600 & 77 & 0.420 & 0.380 \\
LeNet5 & 550 & 18 & 0.156 & 0.148 \\
\midrule
EfficientNet-B0 & 650 & 226 & 0.772 & 0.604 \\
EfficientNet-B0 & 600 & 144 & 0.601 & 0.509 \\
EfficientNet-B0 & 550 & 77 & 0.370 & 0.332 \\
\midrule
Structural VGNN & 650 & 120 & 0.759 & 0.663 \\
Structural VGNN & 600 & 84 & 0.644 & 0.584 \\
Structural VGNN & 550 & 53 & 0.519 & 0.483 \\
\midrule
GraphSAGE & 650 & 123 & 0.776 & 0.676 \\
GraphSAGE & 600 & 81 & 0.679 & 0.617 \\
GraphSAGE & 550 & 55 & 0.511 & 0.475 \\
\bottomrule
\end{tabular}
\caption{Conservative predicted-Green threshold sweep with ground-truth Green fixed at HIC $< 650$. FP is the total false-green count across held-out folds; Green Recall and IoU are vehicle-macro averages.}
\label{tab:sweep}
\end{table}

Lowering the predicted threshold reduces false greens monotonically, but the recall and IoU cost differs sharply across models. EfficientNet-B0 must drop to a threshold of 600 to reach FP 144--still above the FP of GraphSAGE (123) and Structural VGNN (120) \emph{at the nominal threshold}--while giving up 17 points of Green Recall relative to its own nominal operating point and falling below the graph models on every map-quality column. LeNet5 at threshold 550 nearly eliminates false greens (FP 18) but retains only 15.6\% of the true Green region, which defeats the design-opportunity purpose of the map. Threshold conservatism is therefore an operating-point choice on a given model, not a substitute for false-green-aware model selection; the margin-based review priority in Section~\ref{sec:exp-triage} uses the same information in a more targeted way, by keeping the nominal map and routing small-margin Green points to human review.

\subsection{Triage-Score Component Ablation}
\label{sec:supp-component}

The combined triage score is an equal-weight average of three deployment-time components. Table~\ref{tab:component} compares false-green catch@20\% (vehicle-macro) of the combined score against each component used alone, from the same saved predictions. The combined score outperforms every single component for all four models. The strongest single signal is the small-margin predicted-Green component, consistent with the margin stratification in the main text; local inconsistency is not sufficient alone, but it captures a complementary deployment-time cue that supports the composite. This supports keeping the transparent equal-weight design at this stage, while leaving learned weighting as future work.

\begin{table}[!htbp]
\centering
\begin{tabular}{lccccc}
\toprule
Model & Combined & \shortstack{Margin\\(all points)} & \shortstack{Margin\\(pred.\ Green)} & \shortstack{Pred.\ boundary\\proximity} & \shortstack{Local\\inconsistency} \\
\midrule
ResNet18 & \textbf{0.722} & 0.366 & 0.588 & 0.400 & 0.406 \\
EfficientNet-B0 & \textbf{0.708} & 0.404 & 0.572 & 0.459 & 0.348 \\
Structural VGNN & \textbf{0.760} & 0.466 & 0.689 & 0.473 & 0.328 \\
GraphSAGE & \textbf{0.677} & 0.423 & 0.635 & 0.542 & 0.342 \\
\bottomrule
\end{tabular}
\caption{False-green catch@20\% (vehicle-macro) of the combined triage score versus each component used alone, from saved single-seed LOO predictions.}
\label{tab:component}
\end{table}

\subsection{Review Budget for Target False-Green Catch}
\label{sec:supp-budget}

Table~\ref{tab:budget} reports the fraction of evaluation points that must be reviewed to reach 80\% and 90\% vehicle-macro false-green catch with the combined score, from the same saved single-seed LOO predictions as the main text. For the node-level/graph models, capturing 80\% of false greens requires inspecting about 32--35\% of all evaluation points, roughly 56--60\% fewer than uniform random review at the same capture rate. These budgets are retrospective comparisons of ranking quality, not measured savings, and they should not be read independently of the base false-green count: a model that generates many false greens can still achieve a small budget for catching a fixed fraction of them.

\begin{table}[!htbp]
\centering
\begin{tabular}{lrrrr}
\toprule
Model & Budget@80\% & Reduction@80\% & Budget@90\% & Reduction@90\% \\
\midrule
ResNet18 & 0.345 & 0.568 & 0.416 & 0.538 \\
EfficientNet-B0 & \textbf{0.317} & \textbf{0.604} & 0.449 & 0.501 \\
Structural VGNN & 0.323 & 0.596 & \textbf{0.379} & \textbf{0.579} \\
GraphSAGE & 0.349 & 0.564 & 0.393 & 0.563 \\
\bottomrule
\end{tabular}
\caption{Review budget required for 80\% and 90\% vehicle-macro false-green catch with the combined score; Reduction $=$ (target $-$ Budget)/target relative to uniform random review.}
\label{tab:budget}
\end{table}

Taken together, Tables~\ref{tab:sweep}--\ref{tab:budget} support the following retrospective operating rule when false-green capture is the primary objective. Keep the nominal HIC threshold of 650, compare models using both their base false-green count and catch at the chosen budget, rank all valid points by the fixed equal-weight composite, and route the top $K\%$ to additional CAE. Under the saved single-seed comparison in the main text, Structural VGNN provides the best observed false-green operating point at $K=20\%$: 120 total FP and 76.0\% catch. If the capture target is raised to 80\% or 90\%, its retrospective budget rises to 32.3\% or 37.9\%. This is a transparent default, not an optimized decision policy: threshold-adjusted catch, review cost, score weights, and boundary-focused ranking were not jointly optimized, and the bootstrap intervals do not establish a firm model ordering.

\subsection{Residual-Rework Proxy: Scenario, Cancellation Logic, and Sensitivity}
\label{sec:supp-rework}

Table~\ref{tab:rework} reports the residual-rework proxy referenced in Section~\ref{sec:disc}, for review budgets $K\in\{10,20,30\}\%$ alongside the trust-all baseline.

\begin{table}[!htbp]
\centering
\begin{tabular}{lrrrr}
\toprule
Model & Trust all & $K{=}10\%$ & $K{=}20\%$ & $K{=}30\%$ \\
\midrule
ResNet18 & 214 & 133 & 86 & 73 \\
EfficientNet-B0 & 226 & 145 & 87 & 53 \\
Structural VGNN & \textbf{120} & 66 & \textbf{35} & \textbf{30} \\
GraphSAGE & 123 & \textbf{63} & 46 & 41 \\
\bottomrule
\end{tabular}
\caption{Residual miss proxy (person-days; 8 h per miss). $K\%$ columns count residual misses after review; review/additional-CAE costs are excluded. Residual misses are totals across folds, while catch@$K$ in Table~\ref{tab:triage-main} is vehicle-macro-averaged, so the two are not related by simple multiplication.}
\label{tab:rework}
\end{table}

The assumed scenario behind the residual-rework proxy is as follows. If detailed design proceeds while trusting the surrogate's predicted Green map as is, then every point that is in fact false green is later discovered and requires design correction or additional consideration; we call this the \emph{trust-all} baseline. Against this, the review workflow first inspects the top $K\%$ of evaluation points ranked by the combined score, and false greens captured there are assumed to be corrected early, so only the overlooked false greens remain as residual rework. The residual count per held-out vehicle $v$ is $\mathrm{FP}_v\,(1-\mathrm{catch}^{\mathrm{FG}}_v(K))$, summed over the 22 vehicles and converted to person-days at 8 hours per overlooked point.

Two properties of this construction matter for interpretation. First, the 8-hour factor is only a scale assumption: the essential quantity compared is the number of residual false greens, so changing the factor to 4 or 16 hours scales all entries linearly and does not change the relative order between models at the same $K$. Second, the proxy excludes the effort of the pre-check itself. When comparing models at the \emph{same} review budget $K$, the number of pre-checked points is identical, so this checking effort cancels out and the between-model comparison is meaningful. When comparing \emph{different} values of $K$, the number of checked points itself changes, so the table alone cannot determine the effort-minimizing budget; we therefore interpret the table primarily as a between-model comparison at fixed $K$.

The ranking between the two graph models also depends on the budget: at $K=10\%$ GraphSAGE's proxy (63 person-days) is slightly below Structural VGNN's (66), while at $K=20\%$ Structural VGNN (35) is below GraphSAGE (46). This difference rests on saved single-seed predictions, and the multi-seed comparison on Structural-4 found no clear false-green difference among the node-level candidates. What can be asserted robustly is that the node-level/graph models yield a smaller residual-rework proxy than the CNN baselines at every budget considered; the choice between GraphSAGE and Structural VGNN is an operational operating point that depends on which of map quality, seed stability, review budget, and catch rate is emphasized.

\subsection{Training Details and Computing Infrastructure}
\label{sec:supp-training}

All reported full runs use 500 epochs and masked mean-squared error over valid evaluation points, without a learning-rate scheduler, early stopping, or data augmentation. Reported predictions use the final epoch rather than a checkpoint selected by held-out-fold loss. The input images and HIC targets are scaled as described in Section~A, and all neural networks are trained from scratch. Except for ConvNeXt, training batches contain four vehicles/graphs, are shuffled, and use \texttt{drop\_last=True}; thus 20 of the 21 training vehicles contribute in each epoch, with the omitted vehicle varying under shuffling. The main model-specific settings are summarized below; the complete proprietary training implementation is not released.

\begin{table}[!htbp]
\centering
\small
\setlength{\tabcolsep}{3pt}
\begin{tabular}{p{0.22\textwidth}p{0.18\textwidth}p{0.155\textwidth}p{0.125\textwidth}p{0.25\textwidth}}
\toprule
Model family & Input / batch unit & Optimizer & Learning rate & Other final settings \\
\midrule
LeNet5; ResNet18; MobileNetV3-Small; EfficientNet-B0 & $3\times50\times50$ patches; 4 vehicles & Adam, $(0.5,0.9)$ & $1\times10^{-4}$ & torchvision weights: none \\
ConvNeXt-Tiny & valid $3\times50\times50$ patches; 512 patches & AdamW, default betas, weight decay 0.01 & $1\times10^{-4}$ & weights: none; mixed precision \\
Swin Transformer & $3\times650\times950$ render; 4 vehicles & Adam, $(0.5,0.9)$ & $1\times10^{-4}$ & patch 50; embed 128; depths 2/2/2; heads 4/8/16; window 4 \\
Node-level / graph & 247 node slots; 4 vehicles & Adam, default betas & $2\times10^{-4}$ & 120-D patch embedding; 128-D predictor hidden layer; 3 layers/blocks in Tables~\ref{tab:broad}--\ref{tab:ablation}; Table~\ref{tab:seed} uses VGNN 1/2 blocks and GraphSAGE 3 layers; VGNN head count 1 \\
\bottomrule
\end{tabular}
\caption{Recorded final settings for the model families. Invalid node slots are masked from the loss.}
\label{tab:training-settings}
\end{table}

ConvNeXt is the clearest documented model-specific tuning case. A preliminary study on the first four LOO folds compared flat-patch batch sizes $\{256,512,1024\}$ for 200 epochs, with a prior nearly full-batch setting of 5,187 as a reference. Batch 512 was retained because it gave the highest mean HIC-class Accuracy among the three mini-batch candidates and was then run for 500 epochs over all 22 folds. Because the final evaluation includes the four pilot folds, the ConvNeXt row should be read as a tuned diagnostic baseline rather than a fully untouched confirmatory comparison. Other development-time comparisons included vehicle-batch and flat-patch training choices, post-symmetrization, and the graph-source, message-passing-layer, and VGNN-depth variants whose principal results are reported in the paper. No nested cross-validation was performed, so exploratory comparisons may contain selection optimism. No held-out-fold early stopping is used for the reported predictions.

After inference, every predicted HIC map is averaged with its left--right reflection, $(\hat H+\operatorname{flip}_{LR}(\hat H))/2$, before the reported metrics are computed. The first two grid rows and the two outermost columns contain no valid evaluation point in this cohort; they are omitted from the saved analysis maps and do not affect any valid-point metric. All random generators for Python, NumPy, and PyTorch (CPU/CUDA) are fixed and deterministic cuDNN kernels are requested. Single-seed results use seed~0, and the seed study uses $\{0,1,2\}$. Random-4 graph construction is also deterministic, using seed $3003+i$ for anonymized vehicle index $i$.

The recorded AAAI runs used Docker with Python~3.11, PyTorch~2.6.0 (CUDA~11.8), torchvision~0.21.0, and PyTorch Geometric~2.6.1. The additional baseline-CNN runs used one NVIDIA RTX~A6000 (48\,GB). The graph-source, graph-layer, and seed experiments ran on an Ubuntu~24.04 workstation with three NVIDIA RTX~6000 Ada GPUs (48\,GB each), an Intel Xeon w7-3565X CPU, and 256\,GB RAM; each training process used one GPU and LOO folds were parallelized across GPUs. Some table entries reuse frozen baseline predictions for which a complete original host-level CPU/RAM record was not retained; the infrastructure record is therefore partial for those entries.

\subsection{Extended Limitations}
\label{sec:supp-limitations}

This subsection expands the limitations that the main text compresses. (1)~This is retrospective offline validation, not a prospective deployment study: the ranking of review candidates never uses held-out CAE truth, but catch rates and the residual-rework proxy are computed after the truth is revealed, and the person-day conversion is an assumption rather than an observed project saving. (2)~The data come from a single OEM under one design philosophy and a consistent hood-only CAE condition; vehicle-level LOO-CV avoids point-level leakage and evaluates generalization to unseen vehicles, but with 22 vehicles the findings should be read as internal validation in a single-OEM small-data regime. (3)~The input representation centers on local rendered patches and node-level relations and does not systematically include physical coordinates, hood-boundary distance, global position, overall dimensions, curvature, mesh connectivity, or material/contact/boundary conditions; the hard cases in Section~\ref{sec:supp-hardcase} show the consequences. (4)~Evaluation comprehensiveness is bounded: multi-seed evaluation covers representative Structural-4 candidates only, while the triage and rework analyses use saved single-seed predictions to reflect operational use of one fixed trained model rather than an average over retrainings. Catch variability under retraining was not evaluated, and the ConvNeXt batch setting was selected using a four-fold pilot that is part of the final 22-fold evaluation. Thus the fine ranking between GraphSAGE and Structural VGNN may depend on seed, budget, and score design, while ConvNeXt is a tuned reference; the robust claim is the advantage of the node-set model family over independent patch CNNs. (5)~The equal-weight score is hand-designed; boundary-error catch@20\% was 0.341/0.397/0.318/0.286 for ResNet18/EfficientNet-B0/Structural VGNN/GraphSAGE, respectively, and is not used for false-green policy selection. (6)~The practitioner review is an informal confirmation by four pedestrian head-protection CAE engineers, including one of the authors, from the same industrial context as the data--not an independent user study; the presentation format of review candidates, the acceptable false-green risk, the per-phase review budget $K$, and the connection to additional-CAE decisions all require prospective evaluation in real operation.

%% file: AAAI-AISI_arxiv.bbl
\begin{thebibliography}{23}
\providecommand{\natexlab}[1]{#1}

\bibitem[{Amershi et~al.(2019)Amershi, Weld, Vorvoreanu, Fourney, Nushi,
  Collisson, Suh, Iqbal, Bennett, Inkpen, Teevan, Kikin-Gil, and
  Horvitz}]{amershi2019guidelines}
Amershi, S.; Weld, D.; Vorvoreanu, M.; Fourney, A.; Nushi, B.; Collisson, P.;
  Suh, J.; Iqbal, S.; Bennett, P.~N.; Inkpen, K.; Teevan, J.; Kikin-Gil, R.;
  and Horvitz, E. 2019.
\newblock Guidelines for Human-{AI} Interaction.
\newblock In \emph{Proceedings of the 2019 CHI Conference on Human Factors in
  Computing Systems}, 1--13.

\bibitem[{{European New Car Assessment Programme}(2025)}]{euroncap2025vru}
{European New Car Assessment Programme}. 2025.
\newblock {Crash Protection: Vulnerable Road User Impacts Protocol, Version
  1.1}.
\newblock Assessment protocol, Euro NCAP.
\newblock Implementation January 2026.

\bibitem[{Hamilton, Ying, and Leskovec(2017)}]{hamilton2017graphsage}
Hamilton, W.~L.; Ying, R.; and Leskovec, J. 2017.
\newblock Inductive Representation Learning on Large Graphs.
\newblock In \emph{Advances in Neural Information Processing Systems 30
  (NeurIPS)}, 1024--1034.

\bibitem[{Han et~al.(2022)Han, Wang, Guo, Tang, and Wu}]{han2022vig}
Han, K.; Wang, Y.; Guo, J.; Tang, Y.; and Wu, E. 2022.
\newblock Vision {GNN}: An Image Is Worth Graph of Nodes.
\newblock In \emph{Advances in Neural Information Processing Systems 35
  (NeurIPS)}, 8291--8303.

\bibitem[{He et~al.(2016)He, Zhang, Ren, and Sun}]{he2016resnet}
He, K.; Zhang, X.; Ren, S.; and Sun, J. 2016.
\newblock Deep Residual Learning for Image Recognition.
\newblock In \emph{Proceedings of the IEEE Conference on Computer Vision and
  Pattern Recognition (CVPR)}, 770--778.

\bibitem[{Howard et~al.(2019)Howard, Sandler, Chu, Chen, Chen, Tan, Wang, Zhu,
  Pang, Vasudevan, Le, and Adam}]{howard2019mobilenetv3}
Howard, A.; Sandler, M.; Chu, G.; Chen, L.-C.; Chen, B.; Tan, M.; Wang, W.;
  Zhu, Y.; Pang, R.; Vasudevan, V.; Le, Q.~V.; and Adam, H. 2019.
\newblock Searching for {MobileNetV3}.
\newblock In \emph{Proceedings of the IEEE/CVF International Conference on
  Computer Vision (ICCV)}, 1314--1324.

\bibitem[{Ito et~al.(2026)Ito, Katagiri, Nakagawa, Saeki, Shiraishi, and
  Sasaki}]{ito2026fm4science}
Ito, O.; Katagiri, A.; Nakagawa, Y.; Saeki, S.; Shiraishi, J.; and Sasaki, M.
  2026.
\newblock Surrogate-Assisted Pedestrian Protection Design via a Foundation
  Model-Orchestrated Workflow.
\newblock In \emph{ICLR 2026 Workshop on Foundation Models for Science}.
\newblock OpenReview.

\bibitem[{Ito et~al.(2019)Ito, Shiraishi, Imura, Yamatoda, and
  Kumatani}]{ito2019esv}
Ito, O.; Shiraishi, J.; Imura, K.; Yamatoda, T.; and Kumatani, Y. 2019.
\newblock Prediction of Pedestrian Protection Performance Using Machine
  Learning.
\newblock In \emph{Proceedings of the 26th International Technical Conference
  on the Enhanced Safety of Vehicles (ESV)}, 1--10.
\newblock Paper No.\ 19-0031-W.

\bibitem[{Kaushik et~al.(2021)Kaushik, Daphal, Khare, Koralla, and
  Bera}]{kaushik2021sae}
Kaushik, B.; Daphal, P.; Khare, P.; Koralla, S.; and Bera, S. 2021.
\newblock Pedestrian Safety Performance Prediction Using Machine Learning
  Techniques.
\newblock \emph{SAE Technical Paper 2021-26-0026}.

\bibitem[{Kipf and Welling(2017)}]{kipf2017gcn}
Kipf, T.~N.; and Welling, M. 2017.
\newblock Semi-Supervised Classification with Graph Convolutional Networks.
\newblock In \emph{Proceedings of the 5th International Conference on Learning
  Representations (ICLR)}.

\bibitem[{LeCun et~al.(1998)LeCun, Bottou, Bengio, and
  Haffner}]{lecun1998gradient}
LeCun, Y.; Bottou, L.; Bengio, Y.; and Haffner, P. 1998.
\newblock Gradient-Based Learning Applied to Document Recognition.
\newblock \emph{Proceedings of the IEEE}, 86(11): 2278--2324.

\bibitem[{Liu et~al.(2021)Liu, Lin, Cao, Hu, Wei, Zhang, Lin, and
  Guo}]{liu2021swin}
Liu, Z.; Lin, Y.; Cao, Y.; Hu, H.; Wei, Y.; Zhang, Z.; Lin, S.; and Guo, B.
  2021.
\newblock {Swin Transformer}: Hierarchical Vision Transformer Using Shifted
  Windows.
\newblock In \emph{Proceedings of the IEEE/CVF International Conference on
  Computer Vision (ICCV)}, 10012--10022.

\bibitem[{Liu et~al.(2022)Liu, Mao, Wu, Feichtenhofer, Darrell, and
  Xie}]{liu2022convnext}
Liu, Z.; Mao, H.; Wu, C.-Y.; Feichtenhofer, C.; Darrell, T.; and Xie, S. 2022.
\newblock A {ConvNet} for the 2020s.
\newblock In \emph{Proceedings of the IEEE/CVF Conference on Computer Vision
  and Pattern Recognition (CVPR)}, 11976--11986.

\bibitem[{Madras, Pitassi, and Zemel(2018)}]{madras2018predict}
Madras, D.; Pitassi, T.; and Zemel, R. 2018.
\newblock Predict Responsibly: Improving Fairness and Accuracy by Learning to
  Defer.
\newblock In \emph{Advances in Neural Information Processing Systems 31
  (NeurIPS)}, 6150--6160.

\bibitem[{Mozannar and Sontag(2020)}]{mozannar2020consistent}
Mozannar, H.; and Sontag, D. 2020.
\newblock Consistent Estimators for Learning to Defer to an Expert.
\newblock In \emph{Proceedings of the 37th International Conference on Machine
  Learning (ICML)}, 7076--7087.

\bibitem[{Pfaff et~al.(2021)Pfaff, Fortunato, Sanchez-Gonzalez, and
  Battaglia}]{pfaff2021meshgraphnet}
Pfaff, T.; Fortunato, M.; Sanchez-Gonzalez, A.; and Battaglia, P.~W. 2021.
\newblock Learning Mesh-Based Simulation with Graph Networks.
\newblock In \emph{Proceedings of the 9th International Conference on Learning
  Representations (ICLR)}.

\bibitem[{Tan and Le(2019)}]{tan2019efficientnet}
Tan, M.; and Le, Q.~V. 2019.
\newblock {EfficientNet}: Rethinking Model Scaling for Convolutional Neural
  Networks.
\newblock In \emph{Proceedings of the 36th International Conference on Machine
  Learning (ICML)}, 6105--6114.

\bibitem[{Tang et~al.(2026)Tang, Dou, Wang, Huang, and Li}]{tang2026deep}
Tang, H.; Dou, Z.; Wang, X.; Huang, Z.; and Li, Z. 2026.
\newblock Pedestrian Protection Performance Prediction Based on Deep Learning.
\newblock \emph{Machines}, 14(1): 28.

\bibitem[{{United Nations Economic Commission for
  Europe}(2008)}]{unece2008gtr9}
{United Nations Economic Commission for Europe}. 2008.
\newblock {UN Global Technical Regulation No.~9: Pedestrian Safety}.
\newblock Technical Report ECE/TRANS/180/Add.9, UNECE.

\bibitem[{Wilder, Dilkina, and Tambe(2019)}]{wilder2019melding}
Wilder, B.; Dilkina, B.; and Tambe, M. 2019.
\newblock Melding the Data-Decisions Pipeline: Decision-Focused Learning for
  Combinatorial Optimization.
\newblock In \emph{Proceedings of the Thirty-Third AAAI Conference on
  Artificial Intelligence (AAAI)}, 1658--1665.

\bibitem[{{World Health Organization}(2023)}]{who2023}
{World Health Organization}. 2023.
\newblock \emph{{Global Status Report on Road Safety 2023}}.
\newblock Geneva, Switzerland: World Health Organization.

\bibitem[{Wu et~al.(2024)Wu, Luo, Wang, Wang, and Long}]{wu2024transolver}
Wu, H.; Luo, H.; Wang, H.; Wang, J.; and Long, M. 2024.
\newblock {Transolver}: A Fast Transformer Solver for {PDEs} on General
  Geometries.
\newblock In \emph{Proceedings of the 41st International Conference on Machine
  Learning (ICML)}, 53681--53705.

\bibitem[{Zhang et~al.(2025)Zhang, Wang, Li, Zeng et~al.}]{zhang2025dnn}
Zhang, T.; Wang, W.; Li, B.; Zeng, T.; et~al. 2025.
\newblock Deep Neural Network Based Head Injury Criterion Estimation for More
  Efficient Pedestrian Protection Performance Evaluation in Bonnet Structure
  Design.
\newblock \emph{Advances in Engineering Software}, 202: 103867.

\end{thebibliography}
